\pdfoutput=1
\documentclass{article} 
\usepackage[dvipsnames]{xcolor}
\usepackage{arxiv_preprint}

\usepackage{amsmath,amsfonts,bm}

\def\eqref#1{equation~\ref{#1}}

\def\1{\bm{1}}

\def\vc{{\bm{c}}}

\def\vg{{\bm{g}}}

\def\vk{{\bm{k}}}
\def\vl{{\bm{l}}}

\def\vs{{\bm{s}}}

\def\vu{{\bm{u}}}
\def\vv{{\bm{v}}}

\def\vx{{\bm{x}}}
\def\vy{{\bm{y}}}

\DeclareMathAlphabet{\mathsfit}{\encodingdefault}{\sfdefault}{m}{sl}
\SetMathAlphabet{\mathsfit}{bold}{\encodingdefault}{\sfdefault}{bx}{n}

\usepackage{paperabbrv}

\usepackage{hyperref}
\usepackage{url}
\usepackage{amsmath}
\usepackage{amssymb}
\usepackage{graphicx}

\usepackage{multirow}
\usepackage{makecell}
\usepackage{booktabs}
\usepackage{tabularx}
\usepackage{marvosym}

\title{States Before Pixels: Large-scale Text-to-Video Generation in Representation Space}
\firstpagelogos{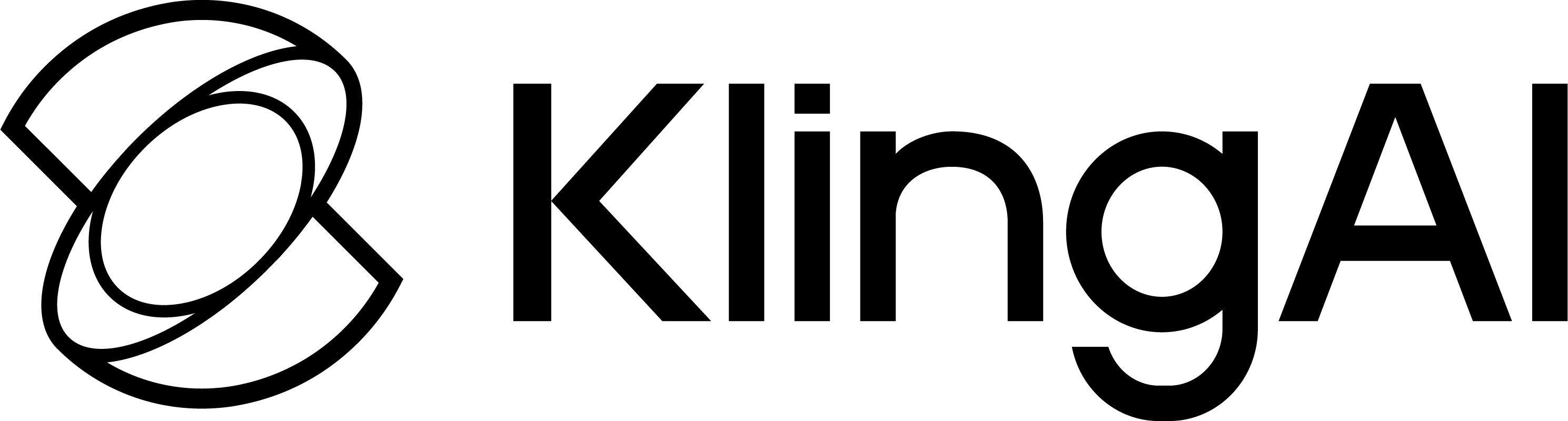}{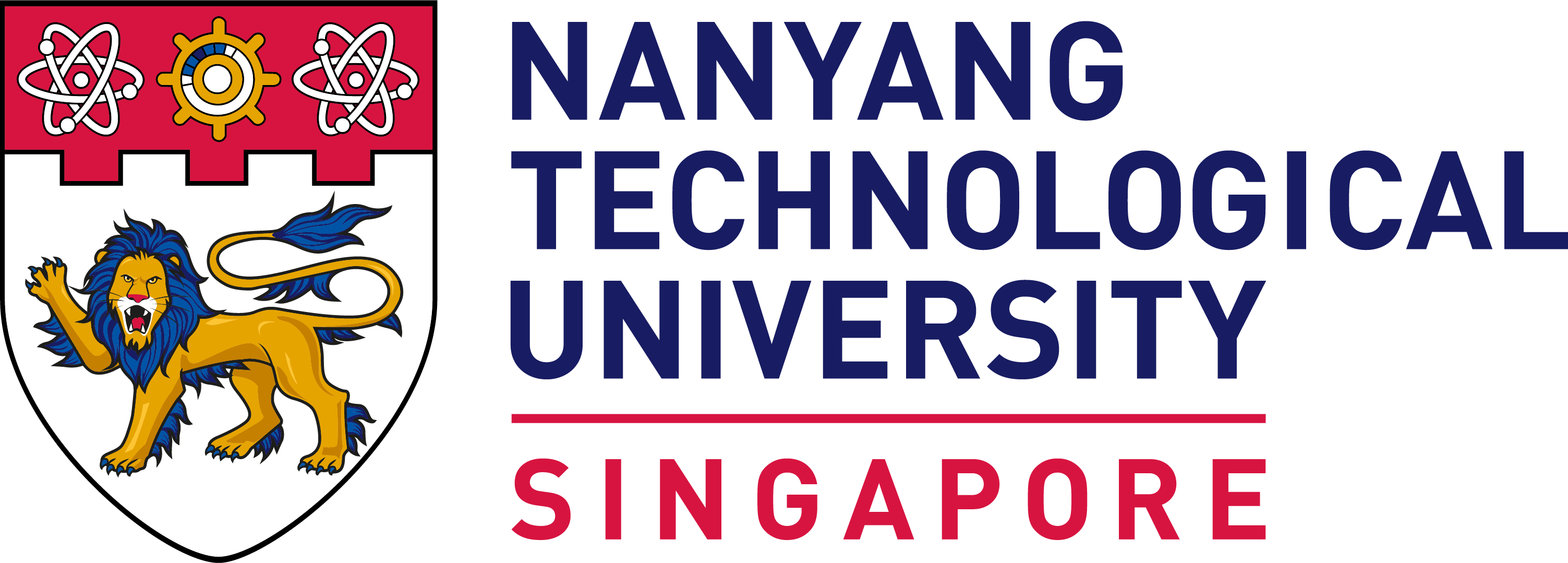}

\author{%
  {\sffamily\bfseries Tianxing Wu}$^{1,2,\dagger}$,
  {\sffamily\bfseries Yuanzheng Ci}$^{2}$,
  {\sffamily\bfseries Kaixin Ding}$^{2,3}$,
  {\sffamily\bfseries Xin Tao}$^{2,\ddagger}$,
  {\sffamily\bfseries Pengfei Wan}$^{2}$,
  {\sffamily\bfseries Ziwei Liu}$^{1,\text{\Letter}}$%
}
\affiliation[1]{Nanyang Technological University}
\affiliation[2]{KlingAI Research}
\affiliation[3]{The University of Hong Kong}
\authornote[\dagger]{This work was conducted during the author's internship at KlingAI.}
\authornote[\ddagger]{Project lead.}
\authornote[\text{\Letter}]{Corresponding author.}
\projectpage{\url{https://tianxingwu.github.io/pages/WorldFlow/}}

\begin{document}

\maketitle

\noindent\begin{minipage}{\linewidth}
    \centering
    \includegraphics[width=\textwidth]{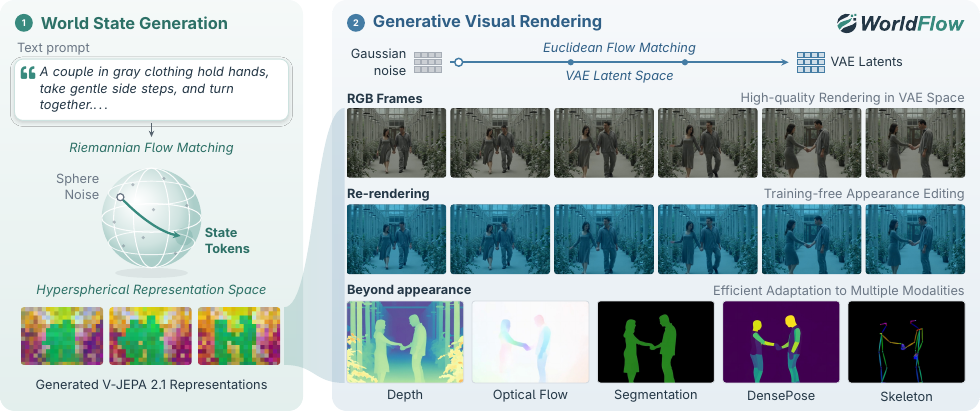}
    \captionof{figure}{
    \textbf{WorldFlow generates world states before pixels.}
    From a text prompt, WorldFlow first generates a latent world state in native
    V-JEPA 2.1 representation space (left; PCA visualization), then renders it
    into high-quality RGB video (right, top).
    The generated state contains semantic, geometric, and dynamic information
    beyond appearance: editing only the second-stage prompt re-renders the same
    state with a new appearance without training (right, middle), and the renderer
    can be efficiently adapted to decode the same state into depth, optical flow,
    segmentation, DensePose, and skeleton (right, bottom).
    }
    \label{fig:teaser}
\end{minipage}

\begin{abstract}

Video representations learned by vision foundation models encode scene semantics and dynamics as spatiotemporal world states beyond pixel appearance. 
While representation autoencoders have shown promise for image generation, representation-space video generation remains largely underexplored, with the higher dimensionality of video representations posing additional challenges.
In this paper, we demonstrate that native video representations can serve as effective modeling targets for large-scale, open-domain text-to-video generation. Our approach, \textbf{\emph{WorldFlow}}, separates world-state modeling from visual rendering: a text-conditioned flow model first generates latent world states directly in native V-JEPA space, and a second-stage flow model then renders these states into high-quality videos in VAE space. This design retains the learned semantic structure of pretrained video representations as the basis for generation, while allowing fine visual details to be synthesized in a space designed for reconstruction. 
To enable effective diffusion-transformer denoising in this high-dimensional representation space, we systematically study its geometry and prediction parameterization.
We find that by conducting Riemannian flow matching on the native representation manifold with $\vv$-prediction, high-dimensional video representations can be effectively modeled without introducing additional compression.
Extensive experiments demonstrate that WorldFlow achieves high-quality text-to-video generation. Beyond RGB, the same generated world states can be readily rendered into well-aligned multimodal outputs such as depth, optical flow, segmentation, and human pose. 
These results demonstrate the feasibility of generating unified world states containing appearance, semantics, geometry, and dynamics within a shared representation.

\end{abstract}

\begin{figure}[p]
    \centering
    \includegraphics[width=\textwidth]{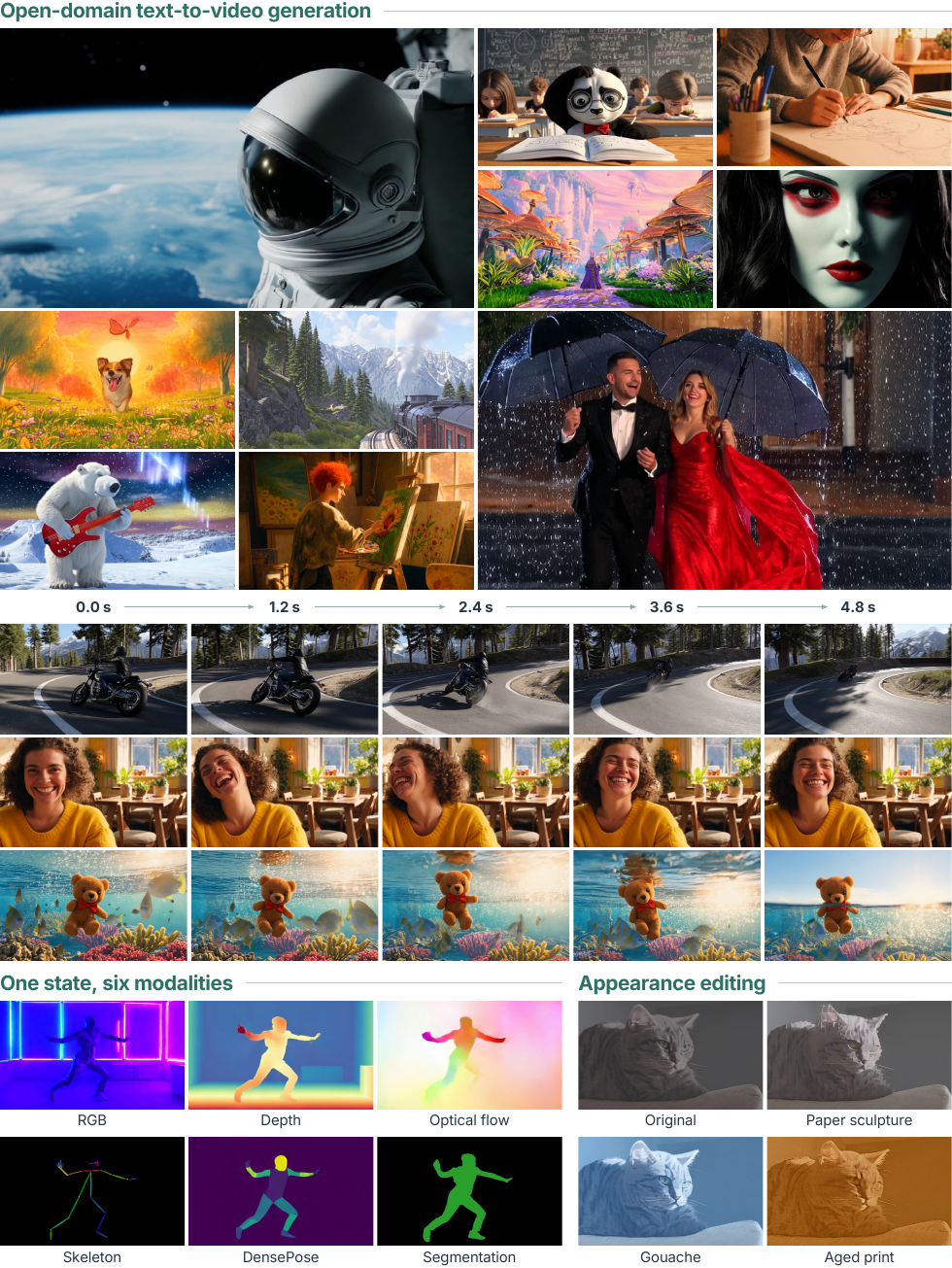}
    \caption{
    \textbf{WorldFlow results.}
    Open-domain text-to-video generation (top), multimodal rendering of a single generated world state (bottom left), and appearance editing (bottom right).
    }
    \label{fig:gallery}
\end{figure}
\clearpage

\section{Introduction}
\label{sec:introduction}

Following the success of latent diffusion models~\citep{rombach2022ldm}, variational autoencoder (VAE)~\citep{kingma2014vae} latents have become the standard modeling target for high-quality video generation~\citep{blattmann2023videoldm,blattmann2023svd,yang2025cogvideox,wan2025wan}. With an encoder-decoder architecture, VAEs compress images and videos into compact latents while preserving sufficient perceptual information for reconstruction; the resulting low-dimensional space makes large-scale training of diffusion~\citep{ho2020ddpm,song2021sde} and flow matching~\citep{lipman2023flow,liu2023rectified,albergo2023interpolants} models practical. However, due to the pixel reconstruction objective, VAEs focus on local visual details and neglect overall semantic structures. On the other hand, high-quality video generation requires more than faithful \textit{appearance} reconstruction: the generated frames are expected to maintain a \textit{consistent internal state} with stable semantics, geometric structure, and motion dynamics. This discrepancy calls for a modeling space that captures such an internal state.

More recently, representations obtained by vision foundation models (VFMs)~\citep{radford2021clip,caron2021dino,he2022mae,tong2022videomae,assran2023ijepa,oquab2023dinov2,bardes2024vjepa,assran2025vjepa2,simeoni2025dinov3} have offered an alternative basis for generation, both as supervision~\citep{yu2025repa} and as direct targets~\citep{zheng2025rae,singh2026raev2}: in image generation, representation autoencoders (RAE)~\citep{zheng2025rae} have shown that semantically structured representations achieve faster convergence than VAE latents. Concurrent work~\citep{guo2026vrae,xie2026videorae} directly extends this paradigm to video, using video representations both as generation target and reconstruction source. However, although containing rich semantics, predictive video representations like V-JEPA are designed to discard pixel details~\citep{lecun2022path,bardes2024vjepa}, making high-quality RGB reconstruction challenging (\eg, \citet{guo2026vrae} report lower reconstruction PSNR for representations than for VAE latents). Our feature similarity analysis (Figs.~\ref{fig:affinity},~\ref{fig:affinity_video}) reflects this dilemma: V-JEPA emphasizes high-level object structure and long-range relations, ideal for generation consistency; while VAE latents focus on color and texture, ideal for reconstruction. This makes us ask:
\begin{rqcard}{RQ1}
\textit{Can we leverage the strength of both spaces (representation and VAE) for video generation?}
\end{rqcard}

Building on this motivation, we propose
\textbf{\emph{WorldFlow}}, a two-stage framework that
\emph{generates latent world states before rendering
their visual appearance}.
A first-stage text-conditioned flow model directly generates world states in native V-JEPA 2.1 representation
space~\citep{murlabadia2026vjepa21}, aiming to leverage its rich semantic organization to model scene structure and dynamics.
A second-stage conditional flow model then operates in the
reconstruction-oriented VAE space, using both the generated
world states and the text prompt to synthesize fine appearance
details not fully determined by the states. 
This paradigm assigns state modeling and visual rendering to spaces suited to their respective roles, combining the merits of both worlds.

Generating world states  poses a further challenge: native spatiotemporal representations are high-dimensional, leading recent methods to introduce compression. Our analysis shows this changes more than dimensionality --- compressed V-JEPA exhibits similarity patterns closer to VAE latents, with weaker object-level associations and long-range consistency (Figs.~\ref{fig:affinity},~\ref{fig:affinity_video}).
To retain the original organization that motivates their use
for state generation in the first place, we further explore:
\begin{rqcard}{RQ2}
\textit{Can we enable direct flow matching in the native, high-dimensional representation space?}
\end{rqcard}

To answer this question,
we consider
both flow geometry and prediction parameterization.
We find that, like most VFM representations, V-JEPA tokens lie on a hyperspherical manifold induced by normalization operations.
Building on Riemannian flow matching~\citep{chen2024rfm,kumar2026rjf}
and JiT~\citep{li2026jit}, we systematically
compare Euclidean and hyperspherical flow paths under both
$\vv$-prediction and $\vx$-prediction.
JiT shows that $\vx$-prediction is far more robust than $\vv$-prediction in high-dimensional Euclidean space; we find that this advantage disappears once the flow is constrained to the hypersphere.
Our findings lead us to adopt hyperspherical flow matching with
$\vv$-prediction: at each sampling step, the model
predicts a tangent velocity at the current state and uses it to guide
an update along the manifold.
This formulation yields significantly faster convergence than the standard Euclidean  $\vv$-prediction baseline, making native video representation generation tractable. 

We evaluate WorldFlow for large-scale, open-domain text-to-video generation, adapting pretrained LTX Video diffusion transformers for both stages. Our experiments demonstrate that native video representations can serve as effective generation targets for high-quality video synthesis, improving consistency and spatial relationships in generated videos.

Notably, WorldFlow models rich world states \emph{beyond RGB appearance}:
generating directly in native representation space allows semantics, scene geometry, motion dynamics, and coarse appearance to grow together within a \textit{shared world state} and remain readily accessible.
We further demonstrate this by decoding the generated states into aligned outputs across modalities such as depth, optical flow, segmentation, and human pose, even when the scene is barely visible in RGB. The same states can also be re-rendered into multiple visual realizations by editing the rendering prompt. 
This perspective motivates future work on video generation as a process of proposing, verifying, and refining world states before visual rendering.
In such a process, control could act directly on a scene's geometry, semantics, and dynamics before its appearance is synthesized.

We summarize our contributions as follows:

\begin{itemize}

\item We propose \textbf{\emph{WorldFlow}}, a two-stage framework that generates latent world states in native representation space and renders their visual appearance in VAE space, achieving high-quality open-domain text-to-video synthesis with improved consistency.

\item We develop an effective flow matching recipe for high-dimensional video representations, combining Riemannian flow matching with $\vv$-prediction. Systematic comparisons demonstrate significantly faster convergence than the Euclidean baseline. To our knowledge, we are the first to enable large-scale generative modeling on native video representations.

\item We show that the generated world state carries rich scene information beyond appearance: it can be decoded into depth, segmentation, optical flow and human pose, remains structured even when the dark scene is nearly invisible in RGB, and supports re-rendering under different appearance prompts. Our findings suggest video representation space as an effective interface for generative world modeling.

\end{itemize}

\section{Related Work}
\label{sec:related_work}

\paragraph{Text-to-video generation.}
Early video diffusion models generate videos directly in pixel space~\citep{ho2022vdm,ho2022imagenvideo,singer2023makeavideo}. Latent diffusion models~\citep{rombach2022ldm} have enabled high-quality video generation in VAE space~\citep{blattmann2023videoldm,blattmann2023svd,brooks2024sora,polyak2024moviegen,kong2024hunyuanvideo,yang2025cogvideox,wan2025wan,zheng2025opensora2,hacohen2025ltxvideo,lightricks2026ltx2}. These methods optimize for reconstruction fidelity and generate directly in pixel-oriented latent spaces. Several concurrent efforts extend generation beyond RGB by jointly modeling multiple modalities such as depth and optical flow~\citep{wang2025aether,davtyan2025videojam}; they typically train a single model on a joint distribution of all target modalities. Our approach differs in that we generate in the representation space of a pretrained video foundation model, producing world states that already encode geometry, semantics and dynamics, and render each modality with a lightweight adapted decoder.

\paragraph{Generative modeling in representation space.}
VFM representations have been used to improve generative models, either as alignment targets for diffusion features or VAE latents~\citep{yu2025repa,yao2025vavae,leng2025repae,zhang2025videorepa}, or as features generated jointly with VAE latents~\citep{kouzelis2025redi}. Representation autoencoders~\citep{zheng2025rae,singh2026raev2} and VFM-based latent spaces~\citep{shi2026svg} demonstrate that representations from vision foundation models such as DINOv2~\citep{oquab2023dinov2} can serve as effective generation targets for images, offering semantic structure that accelerates training. Extending this idea to video, recent work introduces reconstruction-oriented compression to reduce the dimensionality of spatiotemporal representations before generation~\citep{guo2026vrae,xie2026videorae,bai2025semanticgen}. We show that such compression weakens the semantic organization that motivates representation-space generation, and instead model the native, high-dimensional representations directly using Riemannian flow matching~\citep{chen2024rfm,kumar2026rjf}. Other semantic-space generation methods such as BLIP3-o~\citep{chen2025blip3o} and RCG~\citep{li2024rcg} generate pooled or query embeddings rather than dense spatiotemporal states, whereas we generate the full native token grid of a video encoder.

\paragraph{World models.}
Video generation models have been explored as world simulators~\citep{hu2023gaia1,yang2024unisim,brooks2024sora,nvidia2025cosmos}. Predictive world models learn to forecast future states from actions or observations~\citep{ha2018worldmodels,lecun2022path,hafner2025dreamerv3,bardes2024vjepa,bruce2024genie,zhou2025dinowm,assran2025vjepa2}. While they typically focus on deterministic prediction or planning, our work uses probabilistic flow matching to \emph{generate} world states from text, bridging generative video synthesis and world modeling. The generated states then serve as a shared interface from which multiple modalities can be rendered.

\section{Rethinking Modeling Space for Video Generation}

\begin{figure}[t]
    \centering
    \includegraphics[width=0.9\textwidth]{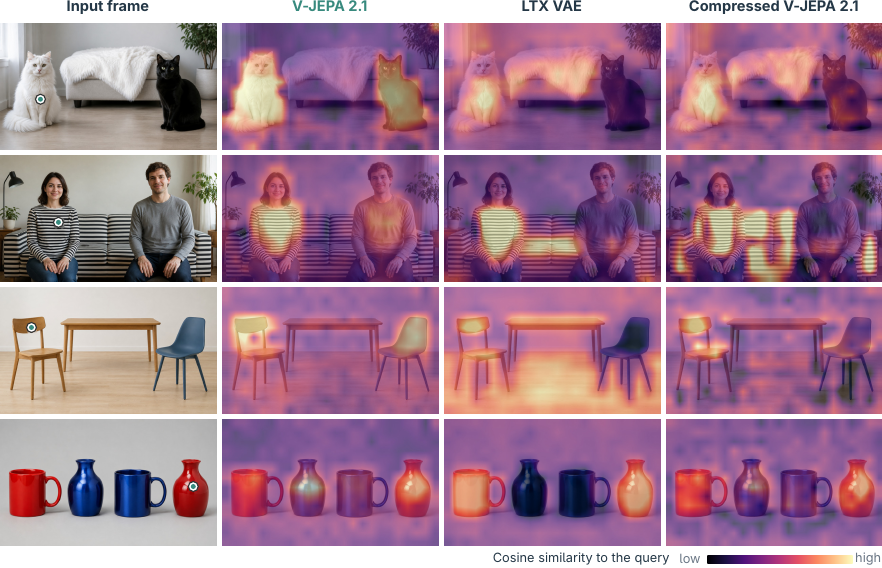}
    \caption{
    \textbf{Patch-wise feature similarity analysis in different spaces}. For each static frame, we sample a query point and compute cosine similarities between the corresponding query patch and other patches in each feature space. V-JEPA 2.1 space exhibits clear clustering around object-level semantic entities, while LTX VAE focuses on color, texture, and local patterns. 
    After a simple compression operation optimized with a reconstruction objective~\citep{guo2026vrae}, however, the compressed V-JEPA 2.1 latent exhibits patterns closer to LTX VAE, suggesting an undesirable shift away from its original semantic organization.
    }
    \label{fig:affinity}
\end{figure}

\begin{figure}[t]
    \centering
    \includegraphics[width=0.9\textwidth]{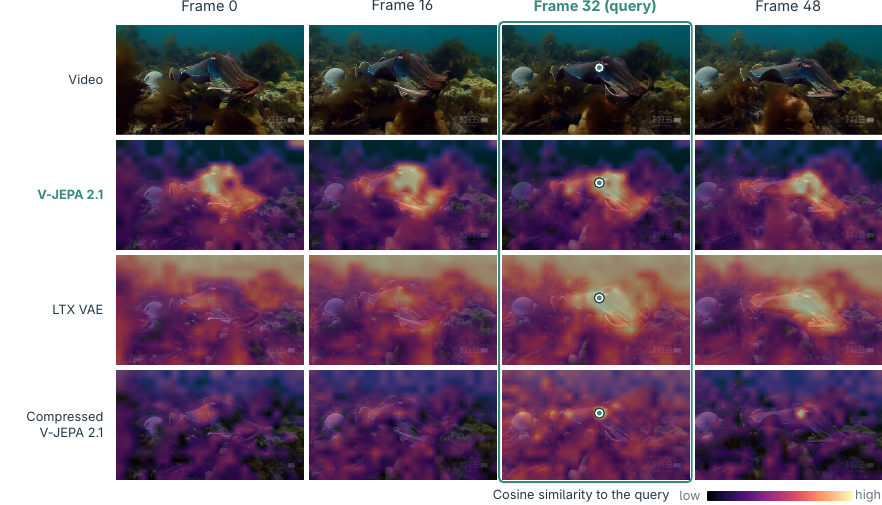}
    \caption{
    \textbf{Patch-wise feature similarity across long-range frames.}
    A query patch is placed on one frame and similarities are computed against
    patches in multiple distant frames.
    Native V-JEPA 2.1 clusters patches belonging to the same object across frames,
    exhibiting long-horizon consistency.
    In contrast, LTX VAE and compressed V-JEPA 2.1 features fail to isolate the
    object from background regions with similar color patterns.
    }
    \label{fig:affinity_video}
\end{figure}

Existing text-to-video methods model a conditional distribution over VAE latents. The VAE's perceptual compression~\citep{rombach2022ldm} makes flow-based modeling practical, but its reconstruction objective biases the latents toward pixel-level appearance, offering limited support for high-level spatiotemporal structures not prominent in RGB. In this section, we introduce an alternative modeling space for video generation, and explain our choice for the proposed method.

\subsection{Representation Space \texorpdfstring{\vs}{vs.} VAE Latent Space}

An ideal modeling space for video generation should not only be able to reconstruct RGB frames, but also capture semantics, geometry, and dynamics that help maintain a consistent world state.
Inspired by representation autoencoders~\citep{zheng2025rae}, we explore the representation space of a video foundation model, V-JEPA 2.1~\citep{murlabadia2026vjepa21}, whose self-supervised features support prediction, planning, and dense understanding, offering a promising potential space for modeling semantic world states.

The predictive objective of V-JEPA, however, deliberately discards pixel detail deemed unpredictable or irrelevant~\citep{lecun2022path,bardes2024vjepa}. Generating these representations and decoding them directly to RGB may therefore also be suboptimal: the appearance details needed for faithful decoding are not fully determined by them. 

To further analyze the properties of the two modeling spaces, we examine similarity patterns of the feature maps extracted by each backbone on the same video as follows. Specifically, we place a query patch on one feature frame and compute cosine similarities against all other patches in all feature frames. Figs.~\ref{fig:affinity} and~\ref{fig:affinity_video} visualize the patterns in static frames and long-range videos, respectively.

\paragraph{VFM representations and VAE latents are complementary.}
As shown in Fig.~\ref{fig:affinity}, the patch-wise similarity patterns in native V-JEPA 2.1 representations follow object-level semantic relationships, while those in LTX VAE follow low-level cues such as color and texture. This reflects their different training objectives: foundation models learn semantic structures through joint-embedding prediction, while VAEs are optimized for visual details through pixel-level reconstruction.

\paragraph{Compression disrupts structure in representations.}
A natural concern is that high-dimensional representations are hard to model, which leads recent methods to introduce additional compression~\citep{guo2026vrae,xie2026videorae,bai2025semanticgen}. However, as Fig.~\ref{fig:affinity} shows, such compression changes more than dimensionality: compressed V-JEPA (from V-RAE~\citep{guo2026vrae}) patterns shift toward those of VAE latents, weakening the original semantic organization -- the very property that motivates generating in representation space. 
This gap becomes more prominent in long-range dynamic scenes (Fig.~\ref{fig:affinity_video}), where native V-JEPA tracks the foreground object across frames while compressed V-JEPA and VAE latents confuse it with texture-similar background.

\subsection{Combining the Merits of Both Spaces}

These observations motivate us to assign each space the role it is suited to: first model semantic world states in \emph{native} V-JEPA 2.1 representation space, then synthesize their visual appearance in VAE space. 

Let $\vc$ denote the text condition, $\vs$ the world
states, and $\vy$ the VAE latents of the corresponding video. Instead of modeling the video in a single space, we propose to model their joint distribution as:

\begin{equation}
    p_{\theta,\phi}(\vs,\vy \mid \vc)
    = p_{\theta}(\vs \mid \vc)\,p_{\phi}(\vy \mid \vs,\vc),
    \label{eq:two_stage}
\end{equation}

where $\theta$ and $\phi$ parameterize the state generator and the generative
visual renderer, respectively. In this way, we disentangle the generation process into two separate tasks, overcoming the tradeoff of generating in one space and leveraging the strengths of both spaces. We introduce our method to model this joint distribution in the next section.

\section{WorldFlow: Modeling World States before Pixels}
\label{sec:method}

\begin{figure}[h]
    \centering
    \includegraphics[width=\textwidth]{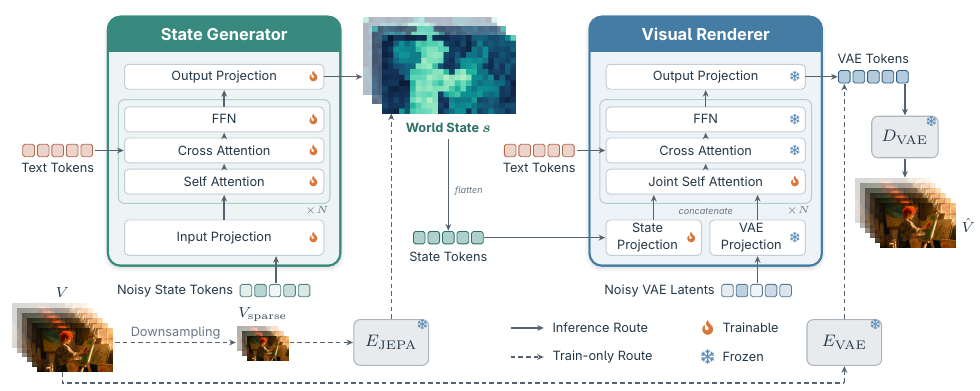}
    \caption{
    \textbf{WorldFlow architecture.}
    The state generator produces sparse latent world states in native V-JEPA 2.1
    representation space, which the visual renderer uses to generate VAE latents
    for RGB decoding. Text conditions both stages through cross-attention, while
    projected state tokens and noisy VAE tokens interact through joint
    self-attention in the renderer. During training, frozen encoders provide
    state and VAE targets; encoded states also serve as renderer conditions.
    We train the full state generator and only the renderer's state
    projection and joint self-attention layers.
    }
    \label{fig:pipeline}
\end{figure}

In this work, we propose \textbf{\textit{WorldFlow}}, a novel video generation paradigm that goes beyond pixels: we model the \textit{underlying
world states} of a video as a sequence of sparse representations containing
spatial structure, temporal dynamics, and rich semantics, before rendering out
their visual \textit{appearance}. 
As shown in Fig.~\ref{fig:pipeline}, the generation process is split into two stages: 
the first stage performs flow matching directly in native V-JEPA representation space, generating latent world states conditioned on the text prompt; the second stage then conducts flow matching in VAE space, rendering visual outputs conditioned on both text and the generated world states.

We describe the two-stage design in Sec.~\ref{sec:pipeline}, the flow-matching recipe for
high-dimensional native representations in Sec.~\ref{sec:stage1}, and the
rendering stage and its extensions in Sec.~\ref{sec:stage2}.

\subsection{WorldFlow Framework}
\label{sec:pipeline}

\paragraph{Modeling targets.}
Let $E_{\mathrm{JEPA}}$ denote the V-JEPA 2.1 encoder and $E_{\mathrm{VAE}},
D_{\mathrm{VAE}}$ the LTX VAE encoder and decoder, all frozen throughout training.
Given a video $V \in \mathbb{R}^{T \times H \times W \times 3}$, we define the generation targets as
\begin{equation}
    \vs = E_{\mathrm{JEPA}}(V_{\mathrm{sparse}}), \qquad
    \vy = E_{\mathrm{VAE}}(V). 
    \label{eq:targets}
\end{equation}

For a video $V$ at $24$~fps, we apply $2\!\times\!2$ spatial resizing and keep one frame in four, giving $V_{\mathrm{sparse}} \in \mathbb{R}^{T/4 \times H/2 \times W/2 \times 3}$ at $6$~fps, which both matches the V-JEPA pretraining setting and reduces dimensionality. The final-layer tokens $\vs$ of size $\tfrac{T}{8}\!\times\!\tfrac{H}{32}\!\times\!\tfrac{W}{32}\!\times\!1664$ are the stage-one target, taken without pooling or compression. Stage two targets the LTX VAE latents $\vy$ of size $\tfrac{T}{8}\!\times\!\tfrac{H}{32}\!\times\!\tfrac{W}{32}\!\times\!128$ encoded from the full-resolution video.

\paragraph{Network architecture.}
We model both stages using the Diffusion Transformer (DiT)~\citep{peebles2023dit} architecture and flow
matching objective~\citep{lipman2023flow,liu2023rectified} (Fig.~\ref{fig:pipeline}). We adopt LTX-2.3~\citep{hacohen2025ltxvideo,lightricks2026ltx2} as the base model
for both the state generator $\theta$ and the renderer $\phi$, with
specific designs.
(1)~For stage one, the LTX backbone is adopted with only the input and output projections replaced to match the channel dimension of~$\vs$. The text prompt~$\vc$, encoded by a frozen Gemma3-12B~\citep{gemma3}, is injected through cross-attention. All parameters along the video-generation path are trained.
(2)~For stage two, state tokens condition the renderer through joint self-attention with the noisy VAE tokens (Sec.~\ref{sec:stage2}), and text again enters through cross-attention. During training the condition is the encoded state~$\vs$; at inference it is the stage-one output~$\hat{\vs}$. Only the state projector and self-attention layers are trained. The audio route is disabled for both stages. 
During inference, state tokens~$\hat{\vs}$ are first sampled from noise~$\bm{\epsilon}_1$, then VAE latents~$\hat{\vy}$ are sampled with noise~$\bm{\epsilon}_2$, and finally decoded into output video~$\hat{V}$:
\begin{equation}
    \hat{\vs} = \theta(\vc,\bm{\epsilon}_1), \qquad
    \hat{\vy} = \phi(\hat{\vs},\vc,\bm{\epsilon}_2), \qquad
    \hat{V} = D_{\mathrm{VAE}}(\hat{\vy}).
    \label{eq:inference}
\end{equation}

\subsection{Enabling Flow Matching in Native Representation Space}
\label{sec:stage1}

Modeling non-compressed native video representations is non-trivial. Even with input downsampling, a 5-second 24-fps 480p clip yields over $5$k state tokens of $1{,}664$ channels, an effective data dimension~\citep{zheng2025rae} near $9\!\times\!10^{6}$. Training with the standard flow matching objective converges poorly at this scale (Fig.~\ref{fig:ablation_stage1}), motivating us to seek a better recipe.

\paragraph{Representation geometry.}
Prior work observes that LayerNorm concentrates image representations such as DINOv2 on a hypersphere of nearly fixed radius, creating a hard shell geometry~\citep{kumar2026rjf}. V-JEPA 2.1 exhibits the same structure: its non-affine LayerNorm produces tokens with zero channel mean and norm close to $\sqrt{C}$, where $C=1664$. Each token $\vs_i$ of $\vs$ in~\eqref{eq:targets} therefore lies on a centered hypersphere $\mathcal{M}_R$:
\begin{equation}
    \vs_i \in \mathcal{M}_R
    = \left\{ \mathbf{z} \in \mathbb{R}^{C} \;\middle|\; \mathbf{1}^{\top}\mathbf{z}=0,\; \|\mathbf{z}\|_2=R \right\},
    \qquad R=\sqrt{C},
    \label{eq:state_manifold}
\end{equation}
where $\mathbf{1}$ is the all-ones vector, so all information is carried by the angular direction $\bar{\vs}_i=\vs_i/R$. Standard flow matching is a geometric mismatch here: its Gaussian source retains radial variation, and its linear interpolation leaves the manifold. This motivates Riemannian flow matching on these tokenwise hyperspheres~\citep{chen2024rfm,kumar2026rjf}, which constructs probability paths intrinsically on the manifold and, unlike Riemannian diffusion models~\citep{debortoli2022riemannian,huang2022riemannian}, is simulation-free on simple geometries such as the hypersphere.

\paragraph{Prediction parameterization.}
The prediction target~\citep{salimans2022progressive} is also reported to matter at high dimension~\citep{li2026jit}: under the manifold assumption, clean data lies on a low-dimensional manifold while noise and velocity are inherently off-manifold, so $\vx$-prediction places lower demands on the network than $\vv$-prediction. Crossing the two factors gives four settings, Euclidean or spherical geometry with $\vv$- or $\vx$-prediction, which we now investigate systematically.

\paragraph{Toy experiment.}
Following the protocol of~\citet{li2026jit}, we first isolate the two factors where the target distribution is known. A two-dimensional distribution is embedded onto a centered hyperspherical shell in $\mathbb{R}^{D}$ by a fixed random projection, holding the intrinsic structure fixed while the ambient dimension $D$ varies; the projection is unknown to the model. We train a five-layer MLP with $256$-dimensional hidden units under each setting, all with the $\vv$-loss so that only geometry and prediction space differ~\citep{li2026jit}, and visualize samples mapped back to two dimensions (Fig.~\ref{fig:toy} in Appendix~\ref{app:toy}).

The results reproduce the failure reported by~\citet{li2026jit}: under Euclidean geometry, $\vv$-prediction degrades with $D$ and fails at high dimension, while $\vx$-prediction remains stable. On the hypersphere this gap disappears and $\vv$-prediction is the most consistent of the four. We therefore conclude not that one prediction space is intrinsically better, but that \emph{once the flow is constrained to the representation manifold, the choice of prediction space ceases to be critical.}

$\vv$-prediction is also favorable in practice. Sampling requires a velocity, so an
$\vx$-prediction model must convert its output at every step through a division
that becomes singular as the noise level vanishes; \citet{li2026jit} clip this
denominator to keep it finite. Predicting $\vv$ needs no such conversion and
supervises directly the quantity used at inference. We therefore adopt
Riemannian flow matching with $\vv$-prediction for stage one, and confirm in
Sec.~\ref{sec:results} that it is also the strongest of the four settings on
real videos.

\paragraph{Training objective.}
We adopt Riemannian flow matching with $\vv$-prediction on $\mathcal{M}_R$, orienting time so that $t=0$ is data and $t=1$ is noise. The source is uniform on $\mathcal{M}_R$, obtained by centering and normalizing an isotropic Gaussian: $\bm{\epsilon}_1 = R\,P\vg/\lVert P\vg \rVert$ with $\vg\sim\mathcal{N}(0,I_C)$ and $P = I - \tfrac{1}{C}\mathbf{1}\mathbf{1}^{\top}$. With $\vl = \log_{\vs_0}(\bm{\epsilon}_1)$, $\omega = \lVert \vl \rVert / R$ the geodesic angle, and $\operatorname{sinc}(a)=\sin(a)/a$, the constant-speed geodesic path and its velocity are
\begin{equation}
    \vs_t = \exp_{\vs_0}(t\vl) = \cos(t\omega)\,\vs_0 + t\operatorname{sinc}(t\omega)\,\vl,
    \qquad
    \vv_t = \dot{\vs}_t = -\omega\sin(t\omega)\,\vs_0 + \cos(t\omega)\,\vl ,
    \label{eq:stage1_path}
\end{equation}
which stays on $\mathcal{M}_R$ with velocity everywhere tangent, so the network output is projected onto $T_{\vs_t}\mathcal{M}_R$ before the loss:
\begin{equation}
    \mathcal{L}_{\theta}
    = \mathbb{E}_{t,\vs_0,\bm{\epsilon}_1}\!\left[\frac{1}{NC}\sum_{i=1}^{N}
    w_i\,
    \big\lVert \Pi_{\vs_{t,i}}\!\big(v_{\theta}(\vs_t,t,\vc)_i\big) - \vv_{t,i}
    \big\rVert^{2} \right],
    \qquad
    w_i = \operatorname{sinc}^{2}\!\big((1-t)\omega_i\big) ,
    \label{eq:stage1_objective}
\end{equation}
where $\Pi_{\vs_t}$ is the tangent projection, $N$ the number of state tokens, and $w_i = \operatorname{sinc}^{2}\!\big((1-t)\omega_i\big)$ the Jacobi regularization weight adopted from~\citet{kumar2026rjf}: since the exponential map on a positively curved manifold is not an isometry, it rescales each token's tangent residual to account for curvature along the arc from $\vs_{t,i}$ to the noise endpoint.

\paragraph{Timestep schedule.}
The training budget over timesteps should be spent where a single step destroys the most signal, which grows with target dimension~\citep{esser2024sd3}. We therefore shift the timestep distribution toward higher noise in proportion to the effective data dimension $NC$~\citep{zheng2025rae}:
\begin{equation}
    t = \sigma(\mu + g), \qquad g \sim \mathcal{N}(0,1),
    \qquad
    \mu = \tfrac{1}{2}\ln\!\big(NC/d_{\mathrm{ref}}\big),
    \label{eq:stage1_schedule}
\end{equation}
with $\sigma(\cdot)$ the logistic function and $d_{\mathrm{ref}}=4096$ the reference dimension, giving $\mu\!\approx\!3.84$. 

\paragraph{Sampling and guidance.}
At inference we integrate along $\mathcal{M}_R$ with $K=30$ Euler steps in the exponential map. We use classifier-free guidance~\citep{ho2022classifier} against a fixed negative prompt $\vc_{\mathrm{neg}}$, together with spatiotemporal skip guidance~\citep{hyung2025stg}, which contrasts the model against a weakened copy $\tilde{v}_{\theta}$ of itself, obtained by replacing the attention output of a single mid-network block with a value bypass. 
Since the main prediction and two guidance terms at a given $\vs_t$ lie in the same tangent space, they are combined linearly without leaving the manifold. After combination, the state is updated by the exponential map. Each step is followed by re-centering and re-normalization, keeping the trajectory on $\mathcal{M}_R$. We give the full expression in Appendix~\ref{app:sampling}.

\subsection{Rendering out the States in VAE Space}

\label{sec:stage2}

\paragraph{Conditional flow matching in VAE space.}
The renderer models $p_{\phi}(\vy \mid \vs, \vc)$ by standard Euclidean flow
matching. Unlike the state generator, VAE latents carry no manifold constraint,
so we use a linear probability path with a Gaussian source and an unweighted
objective:
\begin{equation}
    \vy_t = (1-t)\,\vy + t\,\bm{\epsilon}_2, \qquad \bm{\epsilon}_2 \sim \mathcal{N}(0,I),
    \qquad
    \mathcal{L}_{\phi} = \mathbb{E}\big[\lVert v_{\phi}(\vy_t,t,\vs,\vc) - (\bm{\epsilon}_2 - \vy) \rVert^{2}\big].
    \label{eq:stage2_objective}
\end{equation}
The timestep schedule is inherited from the LTX backbone rather
than~\eqref{eq:stage1_schedule}: the shift $\mu$ is interpolated linearly in the
number of target tokens, which counts the video latent tokens only and excludes
the state tokens appended as conditions. 
Sampling follows the backbone LTX solver and guidance, with the velocity converted to a
denoised endpoint at each step.

\paragraph{State conditioning mechanism.}
State tokens are linearly projected to the backbone width and concatenated with
the noisy video-latent tokens into one sequence, so that a single self-attention
per layer covers interactions within and across the two token types
(Fig.~\ref{fig:pipeline}). The state tokens are assigned a timestep of zero to
mark them as clean, while the video tokens carry the sampled $t$; only the video
tokens are supervised. 
The two token grids use shared RoPE parameters, aligning each token's positional encoding by its original video coordinate rather than by grid index.

\paragraph{Condition noise augmentation.}
The renderer is trained on encoded states $\vs = E_{\mathrm{JEPA}}(V_{\mathrm{sparse}})$
but must operate on \emph{generated} states $\hat{\vs}$ at inference. 
In order to increase robustness against residual noise in generated states, we perturb the clean encoded states during training, similar to noise conditioning augmentation in cascaded diffusion models~\citep{ho2022cascaded}:
\begin{equation}
    \tilde{\vs} = \Pi_{\mathcal{M}}\big(\vs + \sigma\vk\big),
    \qquad \sigma \sim \mathcal{U}(0,\sigma_{\max}),
    \qquad \vk \sim \mathcal{N}(0,I),
    \label{eq:cond_noise}
\end{equation}
where $\Pi_{\mathcal{M}}$ re-centers and re-normalizes onto $\mathcal{M}_R$. The perturbation is applied before the state projector and $\sigma$ is not exposed to the network, so the renderer must become robust to imperfect conditions rather than compensate for a known corruption level. 
We use $\sigma_{\max}=0.8$, and no perturbation is applied at inference.

\paragraph{Beyond naive RGB rendering.}
Because the renderer adds visual detail on top of a scene whose structure and dynamics are determined by the world state, the framework supports applications beyond RGB rendering. Editing only the second-stage prompt renders the same state into different visual realizations, enabling structure-preserving appearance editing; with lightweight adaptation on multimodal data, the renderer can also decode depth, optical flow, segmentation, and human pose from the generated state. We present these applications in Sec.~\ref{sec:editing_multimodal}, analyze the roles of the two rendering conditions in Sec.~\ref{sec:further_analysis}, and give details in Appendix~\ref{app:multimodal_edit}.

\section{Experiments}
\label{sec:experiments}

\subsection{Experimental Setup}
\label{sec:experimental_setup}

\paragraph{Implementation details.}
We generate $768\!\times\!448$, 5\,s videos at 24\,FPS. Both stages are
initialized from LTX-2.3 (22B)~\citep{lightricks2026ltx2} and trained with
AdamW. Stage one trains the full video-generation path for $100$k steps
(batch 32) and continues to $1{,}000$k steps for the full VBench
comparison (Table~\ref{tab:vbench-worldflow}); stage two trains only the self-attention blocks and the state
projector for $10$k steps on clean states, then continues with noise
augmentation in~\eqref{eq:cond_noise} for another $60$k steps. All flow geometry
is computed in FP32; the transformer runs in BF16. Sampling uses $30$ Euler
steps in both stages, with CFG and STG as in~\eqref{eq:stage1_sampling}. Full
hyperparameters are given in Appendix~\ref{app:details}.
The full pipeline requires about
$3\times$ the sampling cost of the single-stage baseline, as stage two concatenates state tokens and doubles the self-attention sequence length. We regard this inference overhead as a main
limitation of the current pipeline.

\paragraph{Dataset.}
For text-to-video generation, we construct an internal million-scale video corpus spanning diverse scenes and
motion types, each paired with a detailed structured caption. The caption is further translated to LTX style with Qwen3.6-35B-A3B~\citep{qwen36_35b_a3b} for training. We hold out $2{,}048$ videos disjoint from the training
set as a validation set, with the split made at the parent-video level so that
clips from the same source video never appear in both sets.
For multimodal rendering, we use a random subset of OpenUni~\citep{huang2026unityvideo}, whose annotations are produced by Depth Anything 2~\citep{yang2024depthanythingv2}, SAM~\citep{kirillov2023sam}, Meta DensePose~\citep{guler2018densepose}, DWPose~\citep{yang2023dwpose} and RAFT~\citep{teed2020raft} for depth, segmentation, DensePose, skeleton and optical flow respectively; each renderer is adapted for $10$k iterations at batch size $16$.

\paragraph{Evaluation protocol.}
We report FVD on the validation set, which shares the training caption distribution and therefore measures fit to the target distribution; we use it for all ablations. We additionally report VBench~\citep{huang2024vbench} on its standard prompt suite, separating the structural and temporal dimensions our method should affect (subject consistency, background consistency, spatial relationship) from appearance measures (aesthetic quality, imaging quality, and color) largely inherited from the renderer. Unless stated otherwise we sample with $w_{\mathrm{cfg}}=3$ for stage one and $4$ for stage two, both with $w_{\mathrm{stg}}=1$, and fix the seed across methods. 

\paragraph{Baselines.}
Our reference is the LTX-2.3 backbone from which both stages are initialized. Since comparing against the released checkpoint alone would confound our contribution with the effect of additional training on our corpus, we also continue-training the backbone on the same data for the same number of steps as a controlled baseline. All baselines are sampled with $w_{\mathrm{cfg}}=4$ and $w_{\mathrm{stg}}=1$.

\subsection{Text-to-Video Generation}
\label{sec:results}

\begin{table}[t]
\centering
\caption{\textbf{Text-to-video generation comparisons.} We compare WorldFlow
with pretrained LTX-2.3 and its continued-training (CT) baseline, fine-tuned on
the same data for $100$k steps. FVD is computed on our held-out validation set
with CFG disabled ($w_{\mathrm{cfg}}=1$); the remaining columns follow the
VBench protocol with each method's selected CFG settings. Higher is better
except for FVD. Best results are shown in \textbf{bold}.}
\label{tab:main}
\footnotesize
\setlength{\tabcolsep}{4pt}
\begin{tabular}{lccccccc}
\toprule
\multirow{2}{*}{Method} & \multirow{2}{*}{FVD $\downarrow$}
& \multicolumn{3}{c}{Temporal Consistency \& Structure}
& \multicolumn{3}{c}{Appearance} \\
\cmidrule(lr){3-5}\cmidrule(lr){6-8}
& & \makecell{Subject\\Consist.} & \makecell{Background\\Consist.}
& \makecell{Spatial\\Relation.}
& \makecell{Aesthetic\\Quality} & \makecell{Imaging\\Quality} & Color \\
\midrule
LTX-2.3   & 99.37 & 90.13 & 93.45 & 81.69 & \textbf{64.82} & \textbf{68.15} & 80.33 \\
LTX-2.3 + CT           & 103.25 & 90.76 & 94.90 & 84.03 & 63.54 & 66.24 & 83.50 \\
\midrule
WorldFlow (100k)                     & \textbf{83.57} & \textbf{92.10} & \textbf{94.94} & \textbf{85.66} & 64.12 & 66.95 & \textbf{84.41} \\
\bottomrule
\end{tabular}
\end{table}

\begin{table*}[t]
\centering
\caption{\textbf{Comparisons with other open-source models.} We compare the full WorldFlow (1,000k steps stage-1 and 70k stage-2) with other open-source text-to-video models across all 16 dimensions of VBench (scores of other models are taken from the official VBench leaderboard). Our method achieves best semantic score while receiving comparable quality score. The best and second-best values among the listed models are shown in \textbf{bold} and \underline{underlined}, respectively.}
\label{tab:vbench-worldflow}
\begingroup
\setlength{\tabcolsep}{2.5pt}
\renewcommand{\arraystretch}{1.15}
\small
\resizebox{\textwidth}{!}{%
\begin{tabular}{@{}l*{19}{r}@{}}
\toprule
Model & \multicolumn{3}{c}{Aggregates} & \multicolumn{7}{c}{Quality dimensions} & \multicolumn{9}{c}{Semantic dimensions} \\
\cmidrule(lr){2-4}\cmidrule(lr){5-11}\cmidrule(l){12-20}
& Total & Quality & Semantic & SC & BC & TF & MS & DD & AQ & IQ & OC & MO & HA & CO & SR & SE & AS & TS & OV \\
\midrule
CogVideoX 1.5 & 82.17 & 82.78 & 79.76 & 96.87 & 97.35 & 98.88 & 98.31 & 50.93 & 62.79 & 65.02 & 87.47 & 69.65 & \underline{97.20} & 87.55 & \underline{80.25} & 52.91 & \textbf{24.89} & 25.19 & \underline{27.30} \\
Wan 2.1 (1.3B) & 83.31 & 85.23 & 75.65 & \underline{97.56} & 97.93 & \textbf{99.55} & 98.52 & 65.19 & 65.46 & 67.01 & 88.81 & 74.83 & 94.00 & 89.20 & 73.04 & 41.96 & 21.81 & 23.13 & 25.50 \\
HunyuanVideo & 83.43 & 85.07 & 76.88 & 97.22 & 97.60 & 99.39 & \textbf{99.05} & \underline{71.94} & 60.28 & 67.24 & 83.48 & 66.71 & 94.40 & \textbf{89.79} & 72.13 & 54.46 & 22.21 & 24.52 & 26.95 \\
Wan 2.1 (14B) & 83.69 & \textbf{85.59} & 76.11 & 97.52 & \textbf{98.09} & \underline{99.46} & 98.30 & 65.46 & \underline{66.07} & \underline{69.43} & 86.28 & 69.58 & 95.40 & 88.59 & 75.39 & 45.75 & 22.64 & 23.19 & 25.91 \\
Wan 2.2 (A14B) & 84.23 & \underline{85.42} & 79.50 & 97.29 & 97.39 & 99.22 & 98.16 & 61.02 & \textbf{67.22} & \textbf{71.75} & 94.06 & \underline{82.10} & 96.40 & 87.43 & 78.39 & \underline{56.80} & 20.39 & 23.64 & 26.12 \\
Open-Sora 2.0 & \underline{84.34} & 85.40 & \underline{80.12} & \textbf{97.71} & \underline{98.00} & 99.40 & \underline{98.69} & 71.39 & 64.39 & 65.66 & \textbf{94.50} & 77.72 & 95.40 & 85.98 & 76.18 & 52.71 & 22.98 & \textbf{25.91} & \textbf{27.50} \\
\midrule
WorldFlow (ours) & \textbf{84.58} & 84.97 & \textbf{83.00} & 95.41 & 97.16 & 99.04 & 97.87 & \textbf{73.61} & 65.37 & 68.39 & \underline{94.40} & \textbf{83.69} & \textbf{99.20} & \underline{89.41} & \textbf{85.90} & \textbf{58.95} & \underline{23.12} & \underline{25.24} & 26.38 \\
\bottomrule
\end{tabular}%
}
\endgroup
\end{table*}

\paragraph{Quantitative results.}
Table~\ref{tab:main} reports the comparison against both baselines, where the continued-training baseline is trained for the same number of steps as WorldFlow ($100$k). For FVD,
we evaluate all methods with CFG disabled ($w_{\mathrm{cfg}}=1$) to reduce
the influence of guidance. For VBench, we evaluate each method with its
selected CFG setting.
WorldFlow improves structural and temporal consistency while maintaining
comparable aesthetic and imaging quality. This is consistent with the affinity
patterns in Fig.~\ref{fig:affinity_video}: native representations capture
high-level structure and long-range relationships, which can facilitate
coherent generation.
We further compare the model with several open-source text-to-video models~\citep{yang2025cogvideox,kong2024hunyuanvideo,wan2025wan,zheng2025opensora2} on full VBench dimensions in Table~\ref{tab:vbench-worldflow}. Notably, WorldFlow achieves comparable quality and superior semantic scores, maintaining strong semantics and spatial relations (MO, HA, SR, SE) under high dynamics (which typically lowers SC and BC on VBench).

\begin{figure}[t]
    \centering
    \includegraphics[width=\textwidth]{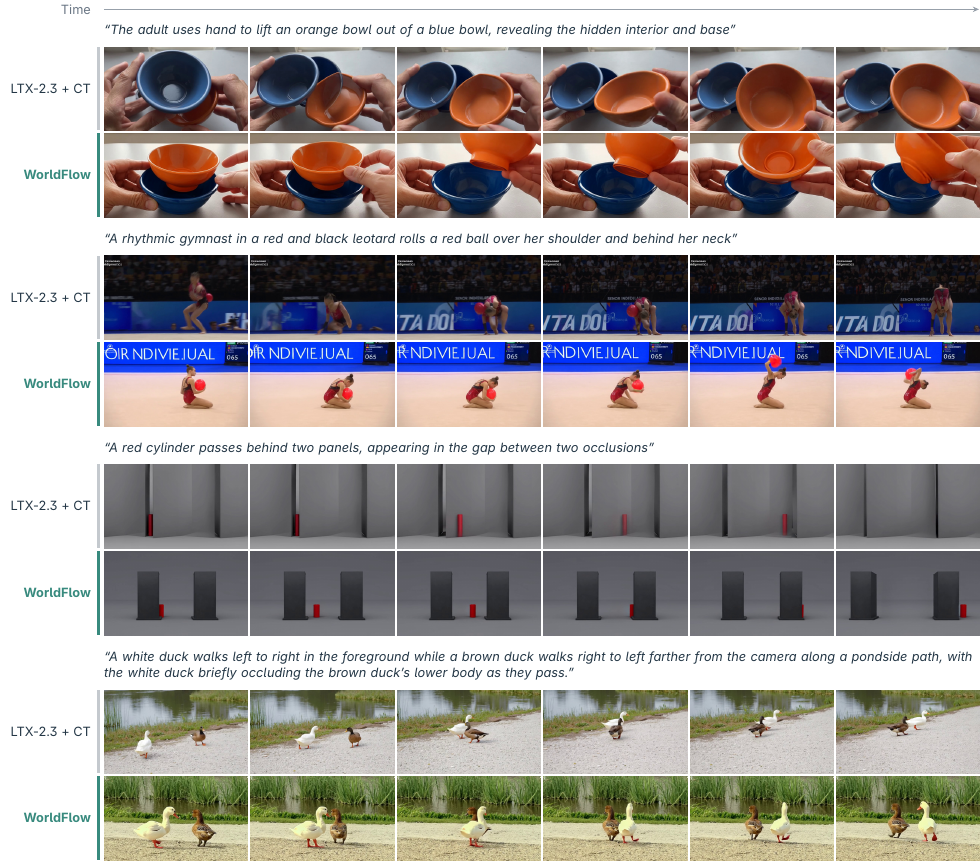}
    \caption{\textbf{Qualitative comparison with the continued-training (CT) baseline.}
    For each prompt, selected frames from the CT baseline (top rows) and WorldFlow
    (bottom rows) are shown in chronological order.
    Prompts involve nested-object manipulation, human--object interaction, and
    occlusion scenarios that require consistent spatial reasoning across time.
    WorldFlow better preserves object geometry and the spatial relations specified
    by the prompts, including the bowls' nesting order, the ball's shape during
    contact, and the spatial relationship between subjects.}
    \label{fig:comparison_appx}
\end{figure}

\paragraph{Qualitative results.}
Fig.~\ref{fig:comparison_appx} compares WorldFlow ($100$k) with the
continued-training (CT) baseline at matched prompts, seeds, and optimization steps.
WorldFlow consistently reproduces the
spatial layout and object identities specified by the prompt throughout the clip,
while the baseline produces visually plausible frames that gradually drift from
the intended structure.

\begin{rqcard}{Answer to RQ1}
Yes. With matched data and training steps, WorldFlow improves FVD and structural and temporal consistency over the baseline while maintaining comparable aesthetic and imaging quality (Table~\ref{tab:main}), and achieves the best VBench semantic score among the compared open-source models (Table~\ref{tab:vbench-worldflow}). Sec.~\ref{sec:further_analysis} further shows that each stage plays its intended role: the generated state determines the scene structure, and the visual renderer refines textures and colors on top of it.
\end{rqcard}

\begin{figure}[!t]
    \centering
    \includegraphics[width=\textwidth]{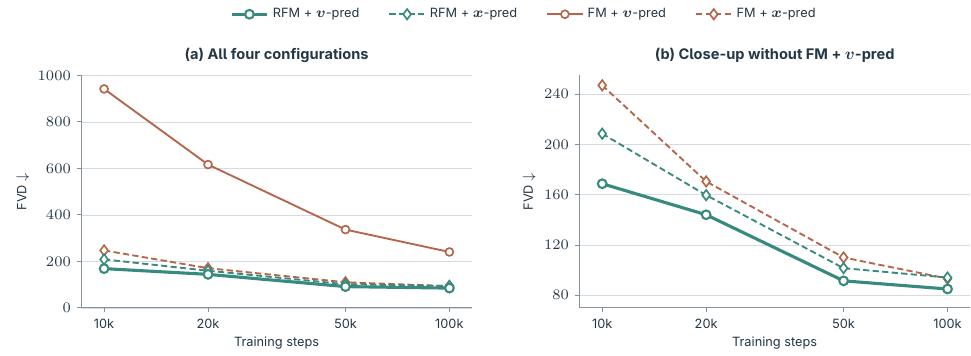}
    \caption{
    \textbf{Ablation study on flow geometry and prediction parameterization.}
    FVD ($\downarrow$) of rendered videos over state-generator training,
    comparing Euclidean flow matching (FM) and hyperspherical Riemannian flow
    matching (RFM) with $\vv$- or $\vx$-prediction.
    \textbf{(a)} All four configurations.
    \textbf{(b)} A closer view of the three configurations excluding Euclidean
    $\vv$-prediction. RFM with $\vv$-prediction achieves the lowest FVD at every
    evaluated checkpoint, whereas Euclidean $\vv$-prediction remains
    substantially worse even after $100$k training steps.
    }
    \label{fig:ablation_stage1}
\end{figure}

\paragraph{Ablation studies.}
Fig.~\ref{fig:ablation_stage1} compares FVD over training across combinations
of flow geometry and prediction parameterization.
Consistent with the toy experiment (Fig.~\ref{fig:toy}), Euclidean flow
matching with $\vv$-prediction fails to converge, whereas the other three
settings are effective. Riemannian flow matching with $\vv$-prediction
achieves the lowest FVD at every evaluated checkpoint.

\begin{rqcard}{Answer to RQ2}
Yes, but not with the standard recipe. Standard Euclidean flow matching with $\vv$-prediction converges poorly in this high-dimensional space and remains substantially worse even after $100$k training steps (Fig.~\ref{fig:ablation_stage1}). Exploring representation geometry and prediction parameterization overcomes this difficulty: constraining the flow to the hyperspherical representation manifold, or switching to $\vx$-prediction, each restores effective training, and Riemannian flow matching with $\vv$-prediction achieves the lowest FVD at every evaluated checkpoint, consistent with the toy experiment in Sec.~\ref{sec:stage1}. This recipe makes direct generation of native V-JEPA 2.1 representations tractable without additional compression.
\end{rqcard}

Table~\ref{tab:ablation_cfg} compares how $w_{\mathrm{cfg}}$ affects FVD in
each stage. Increasing guidance causes only a modest change in the renderer's
FVD, whereas the state generator degrades markedly at $w_{\mathrm{cfg}}=4$.
Although stage one achieves its lowest FVD at $w_{\mathrm{cfg}}=2$, we use
$w_{\mathrm{cfg}}=3$ for stage one and $w_{\mathrm{cfg}}=4$ for stage two to
balance text alignment and generation quality.

Table~\ref{tab:noise_aug} ablates the condition noise augmentation in~\eqref{eq:cond_noise}.
The renderer is trained on states encoded from real videos, but at inference it
renders states generated by stage one, which contain generation errors. We
evaluate renderers trained with and without augmentation in both settings:
rendering encoded states measures the renderer alone, whereas rendering
generated states measures full text-to-video generation under the FVD protocol
of Table~\ref{tab:main}. Absolute FVD differs between the two settings because
generated states are produced from text rather than extracted from real videos;
the comparison of interest is between rows. Augmentation slightly increases FVD
on encoded states, from $14.59$ to $15.12$, but reduces it on generated states,
from $85.36$ to $83.57$, trading a small cost on clean states for robustness to
imperfect ones. Appendix~\ref{app:sensitivity} confirms this robustness by
perturbing encoded states with increasing noise: without augmentation the
renderer breaks down beyond $\sigma=0.2$, whereas with augmentation it degrades
gracefully.

\begin{table}[t]
\begin{minipage}[t]{0.42\textwidth}
\centering
\caption{\textbf{Ablations on inference CFG.} All FVD scores are computed with the other stage CFG disabled (CFG=1).}

\label{tab:ablation_cfg}
\small

\begin{tabular}{lcc}
\toprule
$w_{\mathrm{cfg}}$ & FVD (stage1) $\downarrow$ & FVD (stage2) $\downarrow$ \\
\midrule
1 & 83.57 & 83.57\\
2 & 80.64 & 83.26 \\
3 & 83.44 & 83.66 \\
4 & 93.89 & 85.22\\
\bottomrule
\end{tabular}

\end{minipage}
\hfill
\begin{minipage}[t]{0.54\textwidth}
\centering
\caption{\textbf{Ablations on noise augmentation.} FVD of renderers trained with
and without augmentation. Encoded states are extracted from real videos and
evaluate the renderer alone; generated states come from stage one, as at
text-to-video inference.}
\label{tab:noise_aug}
\small
\begin{tabular}{lcc}
\toprule
\multirow{2}{*}{Renderer}
& \multicolumn{2}{c}{FVD $\downarrow$} \\
\cmidrule(lr){2-3}
& Encoded states & Generated states \\
\midrule
w/o aug. & \textbf{14.59} & 85.36 \\
w/ aug.  & 15.12 & \textbf{83.57} \\
\bottomrule
\end{tabular}
\end{minipage}
\end{table}

\subsection{Multimodal Generation and Appearance Editing}
\label{sec:editing_multimodal}

Due to the states-before-pixels design, WorldFlow can be used beyond text-to-video generation. In this section, we show further applications enabled by the two-stage framework.

\begin{figure}[t]
    \centering
    \includegraphics[width=\textwidth]{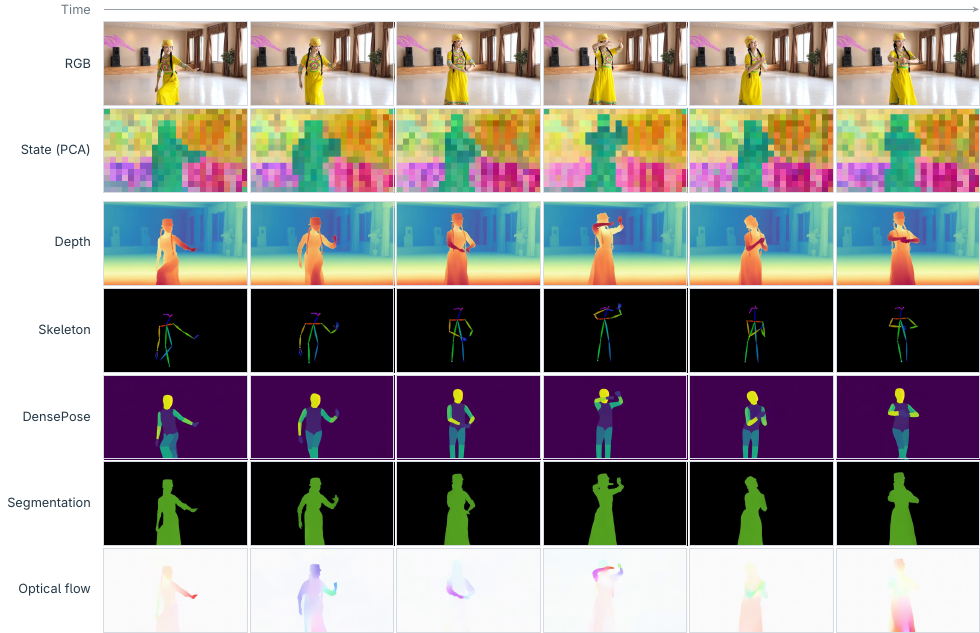}
    \caption{
    \textbf{Multimodal rendering from a shared world state.}
    Starting from the same generated state $\hat{\vs}$, adapted renderers produce spatiotemporally aligned multimodal outputs.
    From top to bottom: generated RGB video, PCA visualization of the generated state, depth, skeleton, DensePose, segmentation, optical flow.
    Non-RGB renderers use \emph{empty text prompts}.
    }
    \label{fig:multimodal}
\end{figure}

\paragraph{Multimodal generation.} Since we model rich self-supervised representations rather than appearance latents in the first stage, the generated world state can be readily decoded to multiple modalities beyond RGB. With lightweight-adapted renderers with only generated state $\hat{\vs}$ and no text prompt as condition, WorldFlow can produce depth, optical flow, segmentation, DensePose, and human skeleton (Fig.~\ref{fig:multimodal}). Notably, the independently rendered multimodal results show accurate spatiotemporal alignment, suggesting a unified scene representation in the generated world state.

Furthermore, we find well-aligned semantic, geometric and motion information can still be rendered out in extreme low-light scenarios (Fig.~\ref{fig:lowlight}), indicating that our state generator can model underlying scene structures without relying on visual appearance.
Implementation details and more visual results are in
Appendix~\ref{app:multimodal}.

\paragraph{Appearance editing.} 
Since the state generator and visual renderer take separate prompts at inference,
holding a generated state $\hat{\vs}$ fixed and varying only the rendering prompt $\vc_y$
edits appearance -- color, material, style, lighting -- while retaining spatiotemporal
organization, without additional training (Fig.~\ref{fig:rerender}). Details are given in Appendix~\ref{app:editing}.

\begin{figure}[t]
    \centering
    \includegraphics[width=\textwidth]{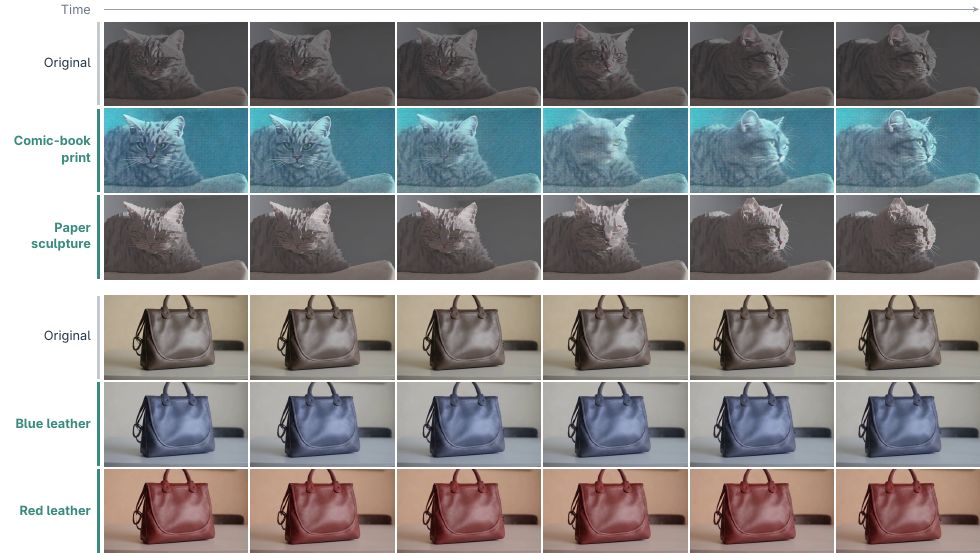}
    \caption{
    \textbf{Re-rendering and appearance editing.}
    With the generated state $\hat{\vs}$ held fixed, varying only the rendering
    prompt $\vc_y$ produces different appearances without additional training.
    For each example, the first row shows the original rendering and the
    following rows show edited results. As shown in the examples, style and material changes are applied to a
    tabby cat and color changes to a leather handbag, while retaining the
    overall scene layout and motion.
    }
    \label{fig:rerender}
\end{figure}

\subsection{Further Analysis: Do Pixels Follow States?}
\label{sec:further_analysis}

\begin{figure}[t]
    \centering
    \includegraphics[width=\textwidth]{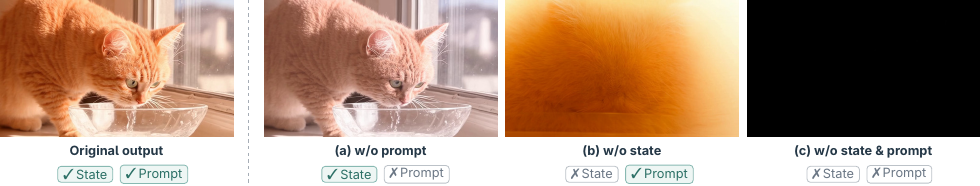}
    \caption{
    \textbf{Analyzing roles of conditions.}
    We remove one condition at a time and compare the variants with the original output. The results suggest that the scene structure is determined by the state and the rendering prompt helps refine appearance details.
    }
    \label{fig:further_analysis}
\end{figure}

\begin{table}[t]
\centering
\caption{\textbf{Quantifying the influence of each renderer condition.} We test
stage-2 conditioning by removing or modifying one condition at a time.
Removing the state collapses the output, removing the prompt barely moves it,
and an appearance edit stays above a fresh sample from a different seed.}
\label{tab:condition}
\footnotesize
\setlength{\tabcolsep}{6pt}
\begin{tabular}{lccc}
\toprule
Condition & State $\vs$ & Prompt $\vc_y$ & DINO sim. $\uparrow$ \\
\midrule
w/o prompt            & \checkmark & ---        & \textbf{0.98} \\
edited prompt & \checkmark & edited     & 0.92 \\
resampled state       & resampled  & \checkmark & 0.76 \\
w/o state             & ---        & \checkmark & 0.36 \\
w/o both              & ---        & ---        & 0.07 \\
\bottomrule
\end{tabular}
\end{table}

The visual renderer is conditioned on two signals: the generated state $\hat{\vs}$ and a rendering prompt $\vc_y$.
This dual conditioning mechanism lets us ask what each condition determines. Is the visual renderer actually producing outputs based on the world states, or just re-generating based on the text prompt with its learned prior? 

To answer this question, we design a simple experiment: disable each of the stage-two conditions and find its influence on the outputs. 
Specifically, we sample $100$ prompts, fix the seed, and generate a reference video with the full pipeline. We then re-run stage two while removing or modifying one condition at a time; each variant is compared with the reference by DINO similarity (Table~\ref{tab:condition}). 
Notably, dropping the prompt leaves similarity at $0.98$, while dropping the state drives it to $0.36$: this suggests that the results are predominantly determined by $\hat{\vs}$.

We further show visualizations in Fig.~\ref{fig:further_analysis} and observe different roles played by the two conditions:

\paragraph{Rendering prompt refines the appearance.}
As shown in Fig.~\ref{fig:further_analysis} (a), when removing the rendering prompt, the spatiotemporal organization stays almost unchanged, while the visual details (color, texture, \etc) become degraded.

\paragraph{Generated states determine the scene.} As shown in Fig.~\ref{fig:further_analysis} (b), when removing the states condition and only keeping the text prompt, the renderer produces structure-less texture videos. In (c), when both conditions are removed, the results turn black. This suggests the renderer does rely on the generated state to determine scene structures, rather than producing random results based on prompts.

This analysis indicates that, as expected, a natural division of labor emerges in the proposed paradigm: the state generator first generates the structure, then the visual renderer refines texture and color on top of it.

\section{Conclusion}
\label{sec:conclusion}

We presented WorldFlow, a two-stage framework that generates latent world states in native video representation space before rendering their visual appearance. Motivated by the complementary strengths of VFM representations and VAE latents, we assign state modeling and visual rendering to spaces suited to their respective roles, combining the merits of both spaces. By formulating state generation as Riemannian flow matching with $\vv$-prediction on the representation manifold, we show that high-dimensional native video representations can be modeled effectively without compression. Large-scale experiments further demonstrate that these representations are effective generation targets for high-quality text-to-video synthesis, improving the structural and temporal consistency of generated videos. Moreover, generating directly in native representation space yields rich world states beyond RGB appearance, which can be decoded into aligned outputs across modalities and re-rendered by editing the rendering prompt alone. This suggests that video representation space can serve as an effective interface for generative world modeling. Such an interface points toward video generation as a process of proposing, verifying, and refining world states before visual rendering, in which control could act directly on a scene's geometry, semantics, and dynamics. We hope these findings encourage further exploration of representation-space generation as a foundation for controllable and interpretable video synthesis.

\section*{Acknowledgments}
\label{sec:Acknowledgments}
We thank Ziqi Huang, Jiehui Huang and Jing He for their fruitful discussions and invaluable help in model evaluation and dataset preparation.

This work uses the project LTX-2.3 released under the Apache License 2.0 and the LTX-2 Community License. We strictly adhered to its license requirements; the original project's copyright notice and license text can be found in its official repository \url{https://github.com/Lightricks/LTX-2}. This work also uses Gemma 3 as the text encoder. We strictly adhered to its terms of use; Gemma is provided under and subject to the Gemma Terms of Use found at \href{https://gemma.ai/resources/terms}{gemma.ai/resources/terms}.

\bibliography{main}

\begin{thebibliography}{74}
\providecommand{\natexlab}[1]{#1}
\providecommand{\url}[1]{\texttt{#1}}
\expandafter\ifx\csname urlstyle\endcsname\relax
  \providecommand{\doi}[1]{doi: #1}\else
  \providecommand{\doi}{doi: \begingroup \urlstyle{rm}\Url}\fi

\bibitem[Albergo \& Vanden-Eijnden(2023)Albergo and Vanden-Eijnden]{albergo2023interpolants}
Michael~S. Albergo and Eric Vanden-Eijnden.
\newblock Building normalizing flows with stochastic interpolants.
\newblock In \emph{International Conference on Learning Representations}, 2023.
\newblock URL \url{https://arxiv.org/abs/2209.15571}.

\bibitem[Assran et~al.(2023)Assran, Duval, Misra, Bojanowski, Vincent, Rabbat, LeCun, and Ballas]{assran2023ijepa}
Mahmoud Assran, Quentin Duval, Ishan Misra, Piotr Bojanowski, Pascal Vincent, Michael Rabbat, Yann LeCun, and Nicolas Ballas.
\newblock Self-supervised learning from images with a joint-embedding predictive architecture.
\newblock In \emph{Proceedings of the IEEE/CVF Conference on Computer Vision and Pattern Recognition}, pp.\  15619--15629, 2023.
\newblock URL \url{https://arxiv.org/abs/2301.08243}.

\bibitem[Assran et~al.(2025)Assran, Bardes, Fan, Garrido, Howes, Komeili, Muckley, Rizvi, Roberts, Sinha, et~al.]{assran2025vjepa2}
Mido Assran, Adrien Bardes, David Fan, Quentin Garrido, Russell Howes, Mojtaba Komeili, Matthew Muckley, Ammar Rizvi, Claire Roberts, Koustuv Sinha, et~al.
\newblock {V-JEPA} 2: Self-supervised video models enable understanding, prediction and planning.
\newblock \emph{arXiv preprint arXiv:2506.09985}, 2025.
\newblock URL \url{https://arxiv.org/abs/2506.09985}.

\bibitem[Bai et~al.(2025)Bai, Wu, Wang, Fu, Zhang, Wang, Shi, Xia, Liu, Hu, Wan, and Gai]{bai2025semanticgen}
Jianhong Bai, Xiaoshi Wu, Xintao Wang, Xiao Fu, Yuanxing Zhang, Qinghe Wang, Xiaoyu Shi, Menghan Xia, Zuozhu Liu, Haoji Hu, Pengfei Wan, and Kun Gai.
\newblock {SemanticGen}: Video generation in semantic space.
\newblock \emph{arXiv preprint arXiv:2512.20619}, 2025.
\newblock URL \url{https://arxiv.org/abs/2512.20619}.

\bibitem[Bardes et~al.(2024)Bardes, Garrido, Ponce, Chen, Rabbat, LeCun, Assran, and Ballas]{bardes2024vjepa}
Adrien Bardes, Quentin Garrido, Jean Ponce, Xinlei Chen, Michael Rabbat, Yann LeCun, Mahmoud Assran, and Nicolas Ballas.
\newblock Revisiting feature prediction for learning visual representations from video.
\newblock \emph{arXiv preprint arXiv:2404.08471}, 2024.
\newblock URL \url{https://arxiv.org/abs/2404.08471}.

\bibitem[Blattmann et~al.(2023{\natexlab{a}})Blattmann, Dockhorn, Kulal, Mendelevitch, Kilian, Lorenz, Levi, English, Voleti, Letts, Jampani, and Rombach]{blattmann2023svd}
Andreas Blattmann, Tim Dockhorn, Sumith Kulal, Daniel Mendelevitch, Maciej Kilian, Dominik Lorenz, Yam Levi, Zion English, Vikram Voleti, Adam Letts, Varun Jampani, and Robin Rombach.
\newblock Stable video diffusion: Scaling latent video diffusion models to large datasets.
\newblock \emph{arXiv preprint arXiv:2311.15127}, 2023{\natexlab{a}}.
\newblock URL \url{https://arxiv.org/abs/2311.15127}.

\bibitem[Blattmann et~al.(2023{\natexlab{b}})Blattmann, Rombach, Ling, Dockhorn, Kim, Fidler, and Kreis]{blattmann2023videoldm}
Andreas Blattmann, Robin Rombach, Huan Ling, Tim Dockhorn, Seung~Wook Kim, Sanja Fidler, and Karsten Kreis.
\newblock Align your latents: High-resolution video synthesis with latent diffusion models.
\newblock In \emph{Proceedings of the IEEE/CVF Conference on Computer Vision and Pattern Recognition}, pp.\  22563--22575, 2023{\natexlab{b}}.
\newblock URL \url{https://arxiv.org/abs/2304.08818}.

\bibitem[Brooks et~al.(2024)Brooks, Peebles, Holmes, DePue, Guo, Jing, Schnurr, Taylor, Luhman, Luhman, Ng, Wang, and Ramesh]{brooks2024sora}
Tim Brooks, Bill Peebles, Connor Holmes, Will DePue, Yufei Guo, Li~Jing, David Schnurr, Joe Taylor, Troy Luhman, Eric Luhman, Clarence Ng, Ricky Wang, and Aditya Ramesh.
\newblock Video generation models as world simulators.
\newblock OpenAI technical report, 2024.
\newblock URL \url{https://openai.com/research/video-generation-models-as-world-simulators}.

\bibitem[Bruce et~al.(2024)Bruce, Dennis, Edwards, Parker-Holder, Shi, Hughes, Lai, Mavalankar, Steigerwald, Apps, et~al.]{bruce2024genie}
Jake Bruce, Michael Dennis, Ashley Edwards, Jack Parker-Holder, Yuge Shi, Edward Hughes, Matthew Lai, Aditi Mavalankar, Richie Steigerwald, Chris Apps, et~al.
\newblock Genie: Generative interactive environments.
\newblock In \emph{International Conference on Machine Learning (ICML)}, 2024.

\bibitem[Caron et~al.(2021)Caron, Touvron, Misra, J{\'e}gou, Mairal, Bojanowski, and Joulin]{caron2021dino}
Mathilde Caron, Hugo Touvron, Ishan Misra, Herv{\'e} J{\'e}gou, Julien Mairal, Piotr Bojanowski, and Armand Joulin.
\newblock Emerging properties in self-supervised vision transformers.
\newblock In \emph{Proceedings of the IEEE/CVF International Conference on Computer Vision}, pp.\  9630--9640, 2021.
\newblock URL \url{https://arxiv.org/abs/2104.14294}.

\bibitem[Chefer et~al.(2025)Chefer, Singer, Zohar, Kirstain, Polyak, Taigman, Wolf, and Sheynin]{davtyan2025videojam}
Hila Chefer, Uriel Singer, Amit Zohar, Yuval Kirstain, Adam Polyak, Yaniv Taigman, Lior Wolf, and Shelly Sheynin.
\newblock {VideoJAM}: Joint appearance-motion representations for enhanced motion generation in video models.
\newblock \emph{arXiv preprint arXiv:2502.02492}, 2025.

\bibitem[Chen et~al.(2025)Chen, Xu, Pan, Hu, Qin, Goldstein, Huang, Zhou, Xie, Savarese, Xue, Xiong, and Xu]{chen2025blip3o}
Jiuhai Chen, Zhiyang Xu, Xichen Pan, Yushi Hu, Can Qin, Tom Goldstein, Lifu Huang, Tianyi Zhou, Saining Xie, Silvio Savarese, Le~Xue, Caiming Xiong, and Ran Xu.
\newblock {BLIP3-o}: A family of fully open unified multimodal models---architecture, training and dataset.
\newblock \emph{arXiv preprint arXiv:2505.09568}, 2025.

\bibitem[Chen \& Lipman(2024)Chen and Lipman]{chen2024rfm}
Ricky T.~Q. Chen and Yaron Lipman.
\newblock Flow matching on general geometries.
\newblock In \emph{International Conference on Learning Representations}, 2024.
\newblock URL \url{https://arxiv.org/abs/2302.03660}.

\bibitem[De~Bortoli et~al.(2022)De~Bortoli, Mathieu, Hutchinson, Thornton, Teh, and Doucet]{debortoli2022riemannian}
Valentin De~Bortoli, Emile Mathieu, Michael Hutchinson, James Thornton, Yee~Whye Teh, and Arnaud Doucet.
\newblock {Riemannian} score-based generative modelling.
\newblock In \emph{Advances in Neural Information Processing Systems}, 2022.
\newblock URL \url{https://arxiv.org/abs/2202.02763}.

\bibitem[Esser et~al.(2024)Esser, Kulal, Blattmann, Entezari, M\"uller, Saini, Levi, Lorenz, Sauer, Boesel, Podell, Dockhorn, English, Lacey, Goodwin, Marek, and Rombach]{esser2024sd3}
Patrick Esser, Sumith Kulal, Andreas Blattmann, Rahim Entezari, Jonas M\"uller, Harry Saini, Yam Levi, Dominik Lorenz, Axel Sauer, Frederic Boesel, Dustin Podell, Tim Dockhorn, Zion English, Kyle Lacey, Alex Goodwin, Yannik Marek, and Robin Rombach.
\newblock Scaling rectified flow transformers for high-resolution image synthesis.
\newblock In \emph{International Conference on Machine Learning (ICML)}, 2024.
\newblock URL \url{https://arxiv.org/abs/2403.03206}.

\bibitem[{Gemma Team}(2025)]{gemma3}
{Gemma Team}.
\newblock Gemma 3 technical report.
\newblock \emph{arXiv preprint arXiv:2503.19786}, 2025.

\bibitem[G{\"u}ler et~al.(2018)G{\"u}ler, Neverova, and Kokkinos]{guler2018densepose}
R{\i}za~Alp G{\"u}ler, Natalia Neverova, and Iasonas Kokkinos.
\newblock {DensePose}: Dense human pose estimation in the wild.
\newblock In \emph{Proceedings of the IEEE Conference on Computer Vision and Pattern Recognition}, pp.\  7297--7306, 2018.
\newblock URL \url{https://arxiv.org/abs/1802.00434}.

\bibitem[Guo et~al.(2026)Guo, Wu, and Fei]{guo2026vrae}
Minghui Guo, Shengqiong Wu, and Hao Fei.
\newblock {V-RAE}: Rethinking video latent spaces for generation.
\newblock \emph{arXiv preprint arXiv:2608.13556}, 2026.
\newblock URL \url{https://arxiv.org/abs/2608.13556}.

\bibitem[Ha \& Schmidhuber(2018)Ha and Schmidhuber]{ha2018worldmodels}
David Ha and J{\"u}rgen Schmidhuber.
\newblock World models.
\newblock \emph{arXiv preprint arXiv:1803.10122}, 2018.
\newblock URL \url{https://arxiv.org/abs/1803.10122}.

\bibitem[HaCohen et~al.(2025)HaCohen, Chiprut, Brazowski, Shalem, Moshe, Richardson, Levin, Shiran, Zabari, Gordon, Panet, Weissbuch, Kulikov, Bitterman, Melumian, and Bibi]{hacohen2025ltxvideo}
Yoav HaCohen, Nisan Chiprut, Benny Brazowski, Daniel Shalem, Dudu Moshe, Eitan Richardson, Eran Levin, Guy Shiran, Nir Zabari, Ori Gordon, Poriya Panet, Sapir Weissbuch, Victor Kulikov, Yaki Bitterman, Zeev Melumian, and Ofir Bibi.
\newblock {LTX-Video}: Realtime video latent diffusion.
\newblock \emph{arXiv preprint arXiv:2501.00103}, 2025.
\newblock URL \url{https://arxiv.org/abs/2501.00103}.

\bibitem[Hafner et~al.(2025)Hafner, Pasukonis, Ba, and Lillicrap]{hafner2025dreamerv3}
Danijar Hafner, Jurgis Pasukonis, Jimmy Ba, and Timothy Lillicrap.
\newblock Mastering diverse control tasks through world models.
\newblock \emph{Nature}, 640\penalty0 (8059):\penalty0 647--653, 2025.
\newblock URL \url{https://doi.org/10.1038/s41586-025-08744-2}.

\bibitem[He et~al.(2022)He, Chen, Xie, Li, Doll{\'a}r, and Girshick]{he2022mae}
Kaiming He, Xinlei Chen, Saining Xie, Yanghao Li, Piotr Doll{\'a}r, and Ross Girshick.
\newblock Masked autoencoders are scalable vision learners.
\newblock In \emph{Proceedings of the IEEE/CVF Conference on Computer Vision and Pattern Recognition}, pp.\  15979--15988, 2022.
\newblock URL \url{https://arxiv.org/abs/2111.06377}.

\bibitem[Ho \& Salimans(2021)Ho and Salimans]{ho2022classifier}
Jonathan Ho and Tim Salimans.
\newblock Classifier-free diffusion guidance.
\newblock In \emph{NeurIPS Workshop on Deep Generative Models and Downstream Applications}, 2021.

\bibitem[Ho et~al.(2020)Ho, Jain, and Abbeel]{ho2020ddpm}
Jonathan Ho, Ajay Jain, and Pieter Abbeel.
\newblock Denoising diffusion probabilistic models.
\newblock In \emph{Advances in Neural Information Processing Systems}, 2020.
\newblock URL \url{https://arxiv.org/abs/2006.11239}.

\bibitem[Ho et~al.(2022{\natexlab{a}})Ho, Chan, Saharia, Whang, Gao, Gritsenko, Kingma, Poole, Norouzi, Fleet, and Salimans]{ho2022imagenvideo}
Jonathan Ho, William Chan, Chitwan Saharia, Jay Whang, Ruiqi Gao, Alexey Gritsenko, Diederik~P. Kingma, Ben Poole, Mohammad Norouzi, David~J. Fleet, and Tim Salimans.
\newblock {Imagen Video}: High definition video generation with diffusion models.
\newblock \emph{arXiv preprint arXiv:2210.02303}, 2022{\natexlab{a}}.
\newblock URL \url{https://arxiv.org/abs/2210.02303}.

\bibitem[Ho et~al.(2022{\natexlab{b}})Ho, Saharia, Chan, Fleet, Norouzi, and Salimans]{ho2022cascaded}
Jonathan Ho, Chitwan Saharia, William Chan, David~J. Fleet, Mohammad Norouzi, and Tim Salimans.
\newblock Cascaded diffusion models for high fidelity image generation.
\newblock \emph{Journal of Machine Learning Research}, 23\penalty0 (47):\penalty0 1--33, 2022{\natexlab{b}}.
\newblock URL \url{https://jmlr.org/papers/v23/21-0635.html}.

\bibitem[Ho et~al.(2022{\natexlab{c}})Ho, Salimans, Gritsenko, Chan, Norouzi, and Fleet]{ho2022vdm}
Jonathan Ho, Tim Salimans, Alexey Gritsenko, William Chan, Mohammad Norouzi, and David~J. Fleet.
\newblock Video diffusion models.
\newblock In \emph{Advances in Neural Information Processing Systems}, pp.\  8633--8646, 2022{\natexlab{c}}.
\newblock URL \url{https://arxiv.org/abs/2204.03458}.

\bibitem[Hu et~al.(2023)Hu, Russell, Yeo, Murez, Fedoseev, Kendall, Shotton, and Corrado]{hu2023gaia1}
Anthony Hu, Lloyd Russell, Hudson Yeo, Zak Murez, George Fedoseev, Alex Kendall, Jamie Shotton, and Gianluca Corrado.
\newblock {GAIA-1}: A generative world model for autonomous driving.
\newblock \emph{arXiv preprint arXiv:2309.17080}, 2023.
\newblock URL \url{https://arxiv.org/abs/2309.17080}.

\bibitem[Huang et~al.(2022)Huang, Aghajohari, Bose, Panangaden, and Courville]{huang2022riemannian}
Chin-Wei Huang, Milad Aghajohari, Avishek~Joey Bose, Prakash Panangaden, and Aaron Courville.
\newblock {Riemannian} diffusion models.
\newblock In \emph{Advances in Neural Information Processing Systems}, pp.\  2750--2761, 2022.
\newblock URL \url{https://arxiv.org/abs/2208.07949}.

\bibitem[Huang et~al.(2026)Huang, Zhang, He, Gao, Cen, Xia, Zhou, Tao, Wan, and Jia]{huang2026unityvideo}
Jiehui Huang, Yuechen Zhang, Xu~He, Yuan Gao, Zhi Cen, Bin Xia, Yan Zhou, Xin Tao, Pengfei Wan, and Jiaya Jia.
\newblock {UnityVideo}: Unified multi-modal multi-task learning for enhancing world-aware video generation.
\newblock In \emph{Proceedings of the IEEE/CVF Conference on Computer Vision and Pattern Recognition (CVPR)}, 2026.

\bibitem[Huang et~al.(2024)Huang, He, Yu, Zhang, Si, Jiang, Zhang, Wu, Jin, Chanpaisit, Wang, Chen, Wang, Lin, Qiao, and Liu]{huang2024vbench}
Ziqi Huang, Yinan He, Jiashuo Yu, Fan Zhang, Chenyang Si, Yuming Jiang, Yuanhan Zhang, Tianxing Wu, Qingyang Jin, Nattapol Chanpaisit, Yaohui Wang, Xinyuan Chen, Limin Wang, Dahua Lin, Yu~Qiao, and Ziwei Liu.
\newblock {VBench}: Comprehensive benchmark suite for video generative models.
\newblock In \emph{Proceedings of the IEEE/CVF Conference on Computer Vision and Pattern Recognition (CVPR)}, 2024.

\bibitem[Hyung et~al.(2025)Hyung, Kim, Hong, Kim, and Choo]{hyung2025stg}
Junha Hyung, Kinam Kim, Susung Hong, Min-Jung Kim, and Jaegul Choo.
\newblock Spatiotemporal skip guidance for enhanced video diffusion sampling.
\newblock In \emph{Proceedings of the IEEE/CVF Conference on Computer Vision and Pattern Recognition (CVPR)}, 2025.

\bibitem[Kingma \& Welling(2014)Kingma and Welling]{kingma2014vae}
Diederik~P. Kingma and Max Welling.
\newblock Auto-encoding variational {Bayes}.
\newblock In \emph{International Conference on Learning Representations}, 2014.
\newblock URL \url{https://arxiv.org/abs/1312.6114}.

\bibitem[Kirillov et~al.(2023)Kirillov, Mintun, Ravi, Mao, Rolland, Gustafson, Xiao, Whitehead, Berg, Lo, Doll{\'a}r, and Girshick]{kirillov2023sam}
Alexander Kirillov, Eric Mintun, Nikhila Ravi, Hanzi Mao, Chloe Rolland, Laura Gustafson, Tete Xiao, Spencer Whitehead, Alexander~C. Berg, Wan-Yen Lo, Piotr Doll{\'a}r, and Ross Girshick.
\newblock Segment anything.
\newblock In \emph{Proceedings of the IEEE/CVF International Conference on Computer Vision}, pp.\  3992--4003, 2023.
\newblock URL \url{https://arxiv.org/abs/2304.02643}.

\bibitem[Kong et~al.(2024)Kong, Tian, Zhang, Min, Dai, Zhou, Xiong, Li, Wu, Zhang, et~al.]{kong2024hunyuanvideo}
Weijie Kong, Qi~Tian, Zijian Zhang, Rox Min, Zuozhuo Dai, Jin Zhou, Jiangfeng Xiong, Xin Li, Bo~Wu, Jianwei Zhang, et~al.
\newblock {HunyuanVideo}: A systematic framework for large video generative models.
\newblock \emph{arXiv preprint arXiv:2412.03603}, 2024.
\newblock URL \url{https://arxiv.org/abs/2412.03603}.

\bibitem[Kouzelis et~al.(2025)Kouzelis, Karypidis, Kakogeorgiou, Gidaris, and Komodakis]{kouzelis2025redi}
Theodoros Kouzelis, Efstathios Karypidis, Ioannis Kakogeorgiou, Spyros Gidaris, and Nikos Komodakis.
\newblock Boosting generative image modeling via joint image-feature synthesis.
\newblock In \emph{Advances in Neural Information Processing Systems}, 2025.
\newblock URL \url{https://arxiv.org/abs/2504.16064}.

\bibitem[Kumar \& Patel(2026)Kumar and Patel]{kumar2026rjf}
Amandeep Kumar and Vishal~M. Patel.
\newblock Learning on the manifold: Unlocking standard diffusion transformers with representation encoders.
\newblock \emph{arXiv preprint arXiv:2602.10099}, 2026.
\newblock URL \url{https://arxiv.org/abs/2602.10099}.

\bibitem[LeCun(2022)]{lecun2022path}
Yann LeCun.
\newblock A path towards autonomous machine intelligence.
\newblock OpenReview, 2022.
\newblock URL \url{https://openreview.net/forum?id=BZ5a1r-kVsf}.
\newblock Position paper, version 0.9.2.

\bibitem[Leng et~al.(2025)Leng, Singh, Hou, Xing, Xie, and Zheng]{leng2025repae}
Xingjian Leng, Jaskirat Singh, Yunzhong Hou, Zhenchang Xing, Saining Xie, and Liang Zheng.
\newblock {REPA-E}: Unlocking {VAE} for end-to-end tuning with latent diffusion transformers.
\newblock In \emph{Proceedings of the IEEE/CVF International Conference on Computer Vision}, pp.\  18262--18272, 2025.
\newblock URL \url{https://arxiv.org/abs/2504.10483}.

\bibitem[Li \& He(2026)Li and He]{li2026jit}
Tianhong Li and Kaiming He.
\newblock Back to basics: Let denoising generative models denoise.
\newblock In \emph{Proceedings of the IEEE/CVF Conference on Computer Vision and Pattern Recognition}, pp.\  36115--36125, 2026.
\newblock URL \url{https://arxiv.org/abs/2511.13720}.

\bibitem[Li et~al.(2024)Li, Katabi, and He]{li2024rcg}
Tianhong Li, Dina Katabi, and Kaiming He.
\newblock Return of unconditional generation: A self-supervised representation generation method.
\newblock In \emph{Advances in Neural Information Processing Systems}, 2024.
\newblock URL \url{https://arxiv.org/abs/2312.03701}.

\bibitem[{Lightricks}(2026)]{lightricks2026ltx2}
{Lightricks}.
\newblock {LTX-2}: Open-weight video diffusion models, 2026.
\newblock URL \url{https://github.com/Lightricks/LTX-2}.
\newblock Model release.

\bibitem[Lipman et~al.(2023)Lipman, Chen, Ben-Hamu, Nickel, and Le]{lipman2023flow}
Yaron Lipman, Ricky T.~Q. Chen, Heli Ben-Hamu, Maximilian Nickel, and Matt Le.
\newblock Flow matching for generative modeling.
\newblock In \emph{International Conference on Learning Representations}, 2023.
\newblock URL \url{https://arxiv.org/abs/2210.02747}.

\bibitem[Liu et~al.(2023)Liu, Gong, and Liu]{liu2023rectified}
Xingchao Liu, Chengyue Gong, and Qiang Liu.
\newblock Flow straight and fast: Learning to generate and transfer data with rectified flow.
\newblock In \emph{International Conference on Learning Representations}, 2023.
\newblock URL \url{https://arxiv.org/abs/2209.03003}.

\bibitem[Mur-Labadia et~al.(2026)Mur-Labadia, Muckley, Bar, Assran, Sinha, Rabbat, LeCun, Ballas, and Bardes]{murlabadia2026vjepa21}
Lorenzo Mur-Labadia, Matthew Muckley, Amir Bar, Mido Assran, Koustuv Sinha, Mike Rabbat, Yann LeCun, Nicolas Ballas, and Adrien Bardes.
\newblock {V-JEPA} 2.1: Unlocking dense features in video self-supervised learning.
\newblock \emph{arXiv preprint arXiv:2603.14482}, 2026.
\newblock URL \url{https://arxiv.org/abs/2603.14482}.

\bibitem[{NVIDIA}(2025)]{nvidia2025cosmos}
{NVIDIA}.
\newblock {Cosmos} world foundation model platform for physical {AI}.
\newblock \emph{arXiv preprint arXiv:2501.03575}, 2025.
\newblock URL \url{https://arxiv.org/abs/2501.03575}.

\bibitem[Oquab et~al.(2024)Oquab, Darcet, Moutakanni, Vo, Szafraniec, Khalidov, Fernandez, Haziza, Massa, El-Nouby, et~al.]{oquab2023dinov2}
Maxime Oquab, Timoth{\'e}e Darcet, Th{\'e}o Moutakanni, Huy Vo, Marc Szafraniec, Vasil Khalidov, Pierre Fernandez, Daniel Haziza, Francisco Massa, Alaaeldin El-Nouby, et~al.
\newblock {DINOv2}: Learning robust visual features without supervision.
\newblock \emph{Transactions on Machine Learning Research}, 2024.

\bibitem[Peebles \& Xie(2023)Peebles and Xie]{peebles2023dit}
William Peebles and Saining Xie.
\newblock Scalable diffusion models with transformers.
\newblock In \emph{Proceedings of the IEEE/CVF International Conference on Computer Vision}, pp.\  4172--4182, 2023.
\newblock URL \url{https://arxiv.org/abs/2212.09748}.

\bibitem[Polyak et~al.(2024)Polyak, Zohar, Brown, Tjandra, Sinha, Lee, Vyas, Shi, Ma, Chuang, et~al.]{polyak2024moviegen}
Adam Polyak, Amit Zohar, Andrew Brown, Andros Tjandra, Animesh Sinha, Ann Lee, Apoorv Vyas, Bowen Shi, Chih-Yao Ma, Ching-Yao Chuang, et~al.
\newblock {Movie Gen}: A cast of media foundation models.
\newblock \emph{arXiv preprint arXiv:2410.13720}, 2024.
\newblock URL \url{https://arxiv.org/abs/2410.13720}.

\bibitem[{Qwen Team}(2026)]{qwen36_35b_a3b}
{Qwen Team}.
\newblock {Qwen3.6-35B-A3B}: Agentic coding power, now open to all, April 2026.
\newblock URL \url{https://qwen.ai/blog?id=qwen3.6-35b-a3b}.

\bibitem[Radford et~al.(2021)Radford, Kim, Hallacy, Ramesh, Goh, Agarwal, Sastry, Askell, Mishkin, Clark, Krueger, and Sutskever]{radford2021clip}
Alec Radford, Jong~Wook Kim, Chris Hallacy, Aditya Ramesh, Gabriel Goh, Sandhini Agarwal, Girish Sastry, Amanda Askell, Pamela Mishkin, Jack Clark, Gretchen Krueger, and Ilya Sutskever.
\newblock Learning transferable visual models from natural language supervision.
\newblock In \emph{International Conference on Machine Learning (ICML)}, pp.\  8748--8763, 2021.
\newblock URL \url{https://arxiv.org/abs/2103.00020}.

\bibitem[Ranftl et~al.(2021)Ranftl, Bochkovskiy, and Koltun]{ranftl2021dpt}
Ren{\'e} Ranftl, Alexey Bochkovskiy, and Vladlen Koltun.
\newblock Vision transformers for dense prediction.
\newblock In \emph{Proceedings of the IEEE/CVF International Conference on Computer Vision}, pp.\  12159--12168, 2021.
\newblock URL \url{https://arxiv.org/abs/2103.13413}.

\bibitem[Rombach et~al.(2022)Rombach, Blattmann, Lorenz, Esser, and Ommer]{rombach2022ldm}
Robin Rombach, Andreas Blattmann, Dominik Lorenz, Patrick Esser, and Bj{\"o}rn Ommer.
\newblock High-resolution image synthesis with latent diffusion models.
\newblock In \emph{Proceedings of the IEEE/CVF Conference on Computer Vision and Pattern Recognition}, 2022.
\newblock URL \url{https://arxiv.org/abs/2112.10752}.

\bibitem[Salimans \& Ho(2022)Salimans and Ho]{salimans2022progressive}
Tim Salimans and Jonathan Ho.
\newblock Progressive distillation for fast sampling of diffusion models.
\newblock In \emph{International Conference on Learning Representations}, 2022.
\newblock URL \url{https://arxiv.org/abs/2202.00512}.

\bibitem[Shi et~al.(2026)Shi, Wang, Zheng, Yuan, Wu, Wang, Wan, Zhou, and Lu]{shi2026svg}
Minglei Shi, Haolin Wang, Wenzhao Zheng, Ziyang Yuan, Xiaoshi Wu, Xintao Wang, Pengfei Wan, Jie Zhou, and Jiwen Lu.
\newblock Latent diffusion model without variational autoencoder.
\newblock In \emph{International Conference on Learning Representations}, 2026.
\newblock URL \url{https://arxiv.org/abs/2510.15301}.

\bibitem[Sim{\'e}oni et~al.(2025)Sim{\'e}oni, Vo, Seitzer, Baldassarre, Oquab, Jose, Khalidov, Szafraniec, Yi, Ramamonjisoa, et~al.]{simeoni2025dinov3}
Oriane Sim{\'e}oni, Huy~V. Vo, Maximilian Seitzer, Federico Baldassarre, Maxime Oquab, Cijo Jose, Vasil Khalidov, Marc Szafraniec, Seungeun Yi, Micha{\"e}l Ramamonjisoa, et~al.
\newblock {DINOv3}.
\newblock \emph{arXiv preprint arXiv:2508.10104}, 2025.
\newblock URL \url{https://arxiv.org/abs/2508.10104}.

\bibitem[Singer et~al.(2023)Singer, Polyak, Hayes, Yin, An, Zhang, Hu, Yang, Ashual, Gafni, Parikh, Gupta, and Taigman]{singer2023makeavideo}
Uriel Singer, Adam Polyak, Thomas Hayes, Xi~Yin, Jie An, Songyang Zhang, Qiyuan Hu, Harry Yang, Oron Ashual, Oran Gafni, Devi Parikh, Sonal Gupta, and Yaniv Taigman.
\newblock {Make-A-Video}: Text-to-video generation without text-video data.
\newblock In \emph{International Conference on Learning Representations}, 2023.
\newblock URL \url{https://arxiv.org/abs/2209.14792}.

\bibitem[Singh et~al.(2026)Singh, Zheng, Wu, Zhang, Shechtman, and Xie]{singh2026raev2}
Jaskirat Singh, Boyang Zheng, Zongze Wu, Richard Zhang, Eli Shechtman, and Saining Xie.
\newblock Improved baselines with representation autoencoders.
\newblock \emph{arXiv preprint arXiv:2605.18324}, 2026.
\newblock URL \url{https://arxiv.org/abs/2605.18324}.

\bibitem[Song et~al.(2021)Song, Sohl-Dickstein, Kingma, Kumar, Ermon, and Poole]{song2021sde}
Yang Song, Jascha Sohl-Dickstein, Diederik~P. Kingma, Abhishek Kumar, Stefano Ermon, and Ben Poole.
\newblock Score-based generative modeling through stochastic differential equations.
\newblock In \emph{International Conference on Learning Representations}, 2021.
\newblock URL \url{https://arxiv.org/abs/2011.13456}.

\bibitem[Team(2025)]{wang2025aether}
Aether Team.
\newblock Aether: Geometric-aware unified world modeling.
\newblock \emph{arXiv preprint arXiv:2503.18945}, 2025.

\bibitem[{Team Wan} et~al.(2025){Team Wan}, Wang, Ai, Wen, Mao, Xie, Chen, Yu, Zhao, Yang, et~al.]{wan2025wan}
{Team Wan}, Ang Wang, Baole Ai, Bin Wen, Chaojie Mao, Chen-Wei Xie, Di~Chen, Feiwu Yu, Haiming Zhao, Jianxiao Yang, et~al.
\newblock {Wan}: Open and advanced large-scale video generative models.
\newblock \emph{arXiv preprint arXiv:2503.20314}, 2025.
\newblock URL \url{https://arxiv.org/abs/2503.20314}.

\bibitem[Teed \& Deng(2020)Teed and Deng]{teed2020raft}
Zachary Teed and Jia Deng.
\newblock {RAFT}: Recurrent all-pairs field transforms for optical flow.
\newblock In \emph{European Conference on Computer Vision}, pp.\  402--419, 2020.
\newblock URL \url{https://arxiv.org/abs/2003.12039}.

\bibitem[Tong et~al.(2022)Tong, Song, Wang, and Wang]{tong2022videomae}
Zhan Tong, Yibing Song, Jue Wang, and Limin Wang.
\newblock {VideoMAE}: Masked autoencoders are data-efficient learners for self-supervised video pre-training.
\newblock In \emph{Advances in Neural Information Processing Systems}, 2022.
\newblock URL \url{https://arxiv.org/abs/2203.12602}.

\bibitem[Xie et~al.(2026)Xie, Wu, Hu, Huang, and Jiang]{xie2026videorae}
Zhihao Xie, Junfeng Wu, Xinting Hu, Junchao Huang, and Li~Jiang.
\newblock {VideoRAE}: Taming video foundation models for generative modeling via representation autoencoders.
\newblock \emph{arXiv preprint arXiv:2607.14088}, 2026.
\newblock URL \url{https://arxiv.org/abs/2607.14088}.

\bibitem[Yang et~al.(2024{\natexlab{a}})Yang, Kang, Huang, Zhao, Xu, Feng, and Zhao]{yang2024depthanythingv2}
Lihe Yang, Bingyi Kang, Zilong Huang, Zhen Zhao, Xiaogang Xu, Jiashi Feng, and Hengshuang Zhao.
\newblock Depth anything {V2}.
\newblock In \emph{Advances in Neural Information Processing Systems}, 2024{\natexlab{a}}.
\newblock URL \url{https://arxiv.org/abs/2406.09414}.

\bibitem[Yang et~al.(2024{\natexlab{b}})Yang, Du, Ghasemipour, Tompson, Kaelbling, Schuurmans, and Abbeel]{yang2024unisim}
Sherry Yang, Yilun Du, Kamyar Ghasemipour, Jonathan Tompson, Leslie Kaelbling, Dale Schuurmans, and Pieter Abbeel.
\newblock Learning interactive real-world simulators.
\newblock In \emph{International Conference on Learning Representations}, 2024{\natexlab{b}}.
\newblock URL \url{https://arxiv.org/abs/2310.06114}.

\bibitem[Yang et~al.(2023)Yang, Zeng, Yuan, and Li]{yang2023dwpose}
Zhendong Yang, Ailing Zeng, Chun Yuan, and Yu~Li.
\newblock Effective whole-body pose estimation with two-stages distillation.
\newblock In \emph{Proceedings of the IEEE/CVF International Conference on Computer Vision Workshops}, pp.\  4212--4222, 2023.
\newblock URL \url{https://arxiv.org/abs/2307.15880}.

\bibitem[Yang et~al.(2025)Yang, Teng, Zheng, Ding, Huang, Xu, Yang, Hong, Zhang, Feng, Yin, Zhang, Wang, Cheng, Xu, Gu, Dong, and Tang]{yang2025cogvideox}
Zhuoyi Yang, Jiayan Teng, Wendi Zheng, Ming Ding, Shiyu Huang, Jiazheng Xu, Yuanming Yang, Wenyi Hong, Xiaohan Zhang, Guanyu Feng, Da~Yin, Yuxuan Zhang, Weihan Wang, Yean Cheng, Bin Xu, Xiaotao Gu, Yuxiao Dong, and Jie Tang.
\newblock {CogVideoX}: Text-to-video diffusion models with an expert transformer.
\newblock In \emph{International Conference on Learning Representations}, pp.\  83048--83077, 2025.
\newblock URL \url{https://proceedings.iclr.cc/paper_files/paper/2025/file/ce31378e9f41d8907e97dab172b6c559-Paper-Conference.pdf}.

\bibitem[Yao et~al.(2025)Yao, Yang, and Wang]{yao2025vavae}
Jingfeng Yao, Bin Yang, and Xinggang Wang.
\newblock Reconstruction vs. generation: Taming optimization dilemma in latent diffusion models.
\newblock In \emph{Proceedings of the IEEE/CVF Conference on Computer Vision and Pattern Recognition}, pp.\  15703--15712, 2025.
\newblock URL \url{https://arxiv.org/abs/2501.01423}.

\bibitem[Yu et~al.(2025)Yu, Kwak, Jang, Jeong, Huang, Shin, and Xie]{yu2025repa}
Sihyun Yu, Sangkyung Kwak, Huiwon Jang, Jongheon Jeong, Jonathan Huang, Jinwoo Shin, and Saining Xie.
\newblock Representation alignment for generation: Training diffusion transformers is easier than you think.
\newblock In \emph{International Conference on Learning Representations}, 2025.
\newblock URL \url{https://arxiv.org/abs/2410.06940}.

\bibitem[Zhang et~al.(2025)Zhang, Liao, Zhang, Meng, Wan, Yan, and Cheng]{zhang2025videorepa}
Xiangdong Zhang, Jiaqi Liao, Shaofeng Zhang, Fanqing Meng, Xiangpeng Wan, Junchi Yan, and Yu~Cheng.
\newblock {VideoREPA}: Learning physics for video generation through relational alignment with foundation models.
\newblock In \emph{Advances in Neural Information Processing Systems}, 2025.
\newblock URL \url{https://arxiv.org/abs/2505.23656}.

\bibitem[Zheng et~al.(2025{\natexlab{a}})Zheng, Ma, Tong, and Xie]{zheng2025rae}
Boyang Zheng, Nanye Ma, Shengbang Tong, and Saining Xie.
\newblock Diffusion transformers with representation autoencoders.
\newblock \emph{arXiv preprint arXiv:2510.11690}, 2025{\natexlab{a}}.
\newblock URL \url{https://arxiv.org/abs/2510.11690}.

\bibitem[Zheng et~al.(2025{\natexlab{b}})Zheng, Peng, Lou, Shen, Young, Guo, Wang, Xu, Liu, Jiang, et~al.]{zheng2025opensora2}
Zangwei Zheng, Xiangyu Peng, Yuxuan Lou, Chenhui Shen, Tom Young, Xinying Guo, Binluo Wang, Hang Xu, Hongxin Liu, Mingyan Jiang, et~al.
\newblock {Open-Sora} 2.0: Training a commercial-level video generation model in \$200k.
\newblock \emph{arXiv preprint arXiv:2503.09642}, 2025{\natexlab{b}}.
\newblock URL \url{https://arxiv.org/abs/2503.09642}.

\bibitem[Zhou et~al.(2025)Zhou, Pan, LeCun, and Pinto]{zhou2025dinowm}
Gaoyue Zhou, Hengkai Pan, Yann LeCun, and Lerrel Pinto.
\newblock {DINO-WM}: World models on pre-trained visual features enable zero-shot planning.
\newblock In \emph{International Conference on Machine Learning (ICML)}, 2025.
\newblock URL \url{https://arxiv.org/abs/2411.04983}.

\end{thebibliography}
\bibliographystyle{iclr2027_conference}

\newpage
\appendix
\begin{center}
{\Large\bf Appendix}
\end{center}

\section{Model and Training Details}
\label{app:details}

\subsection{Model Configuration}

Both stages initialize independently from the pretrained LTX-2.3 video path (without audio path). Stage one replaces its input/output projections to model native V-JEPA tokens, while stage two adds a state projector. Table~\ref{tab:architecture_config} specifies the architecture and trainable modules; the feature encoders and text connectors remain frozen.

\begin{table}[htbp]
\centering
\caption{\textbf{Architecture and modeling targets.} }
\label{tab:architecture_config}
\small
\setlength{\tabcolsep}{4pt}
\renewcommand{\arraystretch}{1.1}
\begin{tabularx}{\textwidth}{@{}>{\raggedright\arraybackslash}p{0.28\textwidth}>{\raggedright\arraybackslash}X>{\raggedright\arraybackslash}X@{}}
\toprule
Configuration & Stage 1: State Generator & Stage 2: Visual Renderer \\
\midrule
\multicolumn{3}{@{}l}{\textit{Modeling target}} \\
Target encoder & V-JEPA 2.1 ViT-G & LTX VAE \\
Encoder input & $32$ frames, $384\times224$, $6$ fps & $121$ frames, $768\times448$, $24$ fps \\
Target grid & $16\times14\times24\times1664$ & $16\times14\times24\times128$ \\
Target normalization & Zero channel mean; norm $\sqrt{1664}$ & Per-channel latent statistics \\
\midrule
\multicolumn{3}{@{}l}{\textit{Transformer Backbone}} \\
Transformer initialization & LTX-2.3-22B-dev video path & LTX-2.3-22B-dev video path \\
Blocks / hidden width & $48$ / $4096$ & $48$ / $4096$ \\
Heads / head dimension & $32$ / $128$ & $32$ / $128$ \\
FFN width / activation & $16384$ / approximate GELU & $16384$ / approximate GELU \\
Block / attention norm & RMSNorm / QK RMSNorm & RMSNorm / QK RMSNorm \\
Token patch size $(t,h,w)$ & $(1,1,1)$ & $(1,1,1)$ \\
Self-attention & Full spatiotemporal; $5376$ tokens & Joint VAE--state; $5376+5376$ tokens \\
Text conditioning & Per-block cross-attention & Per-block cross-attention \\
Text encoder / max. length & Gemma-3-12B / $1024$ tokens & Gemma-3-12B / $1024$ tokens \\
State projector & --- & Linear, $1664\rightarrow4096$ \\
Position encoding & 3D split RoPE & 3D split RoPE; shared physical coordinates \\
RoPE base / max. positions & $10000$ / $(20,2048,2048)$ & $10000$ / $(20,2048,2048)$ \\
\midrule
\multicolumn{3}{@{}l}{\textit{Trainable modules}} \\
Trainable parameters & $13.137$B & $3.236$B \\
Trainable modules & Full video path & Self-attention, new state projector \\
\bottomrule
\end{tabularx}
\end{table}

\paragraph{State conditioning and positional alignment.}
Stage two jointly attends over state and VAE tokens, with text supplied through separate cross-attention. Both token streams use RoPE in shared physical spatiotemporal coordinates, retaining their respective temporal centers. The input state remains fixed across denoising steps; only VAE tokens are predicted.

\subsection{Training Recipe}

Stage one's warmup, cosine-decay, and constant-learning-rate segments use the same objective and trainable modules. Stage two first trains for $10$k steps on clean encoded states, then continues for $60$k steps with noise augmentation at a constant learning rate (Table~\ref{tab:training_recipe}). One perturbation strength is sampled per video; Gaussian noise is added before tokenwise centering, normalization, and state projection. The trainable modules remain unchanged between phases.

\begin{table}[htbp]
\centering
\caption{\textbf{Training recipe.} Stage~2 has a clean-condition phase followed by a noise-augmentation phase. Time follows $t=0$ for data and $t=1$ for noise.}
\label{tab:training_recipe}
\footnotesize
\setlength{\tabcolsep}{4pt}
\renewcommand{\arraystretch}{1.1}
\begin{tabularx}{\textwidth}{@{}>{\raggedright\arraybackslash}p{0.235\textwidth}>{\raggedright\arraybackslash}X>{\raggedright\arraybackslash}X>{\raggedright\arraybackslash}X@{}}
\toprule
Configuration & Stage 1 & Stage 2: Phase 1 & Stage 2: Phase 2 \\
 &  & Clean conditions & Perturbed conditions \\
\midrule
\multicolumn{4}{@{}l}{\textit{Optimization}} \\
Global steps & $0$--$100$k & $0$--$10$k & $10$k--$70$k \\
Global batch size & $32$ & $8$ & $8$ \\
Optimizer & \multicolumn{3}{l}{AdamW; $(\beta_1,\beta_2)=(0.9,0.999)$, $\epsilon=10^{-8}$} \\
Weight decay / clip norm & \multicolumn{3}{l}{$0.01$ / $1.0$ (global norm)} \\
Peak learning rate & $3\times10^{-5}$ for backbone; $10^{-4}$ for new I/O & $10^{-4}$ & $10^{-5}$ \\
Warmup & $1$k steps & None & None \\
Decay interval & Cosine, $1$k--$60$k & Linear, $0$--$10$k & None \\
Final learning rate & $10^{-5}$ & $10^{-5}$ & $10^{-5}$ \\
Constant-LR interval & $60$k--$100$k & --- & $10$k--$70$k \\
Training precision & BF16 mixed precision & BF16 mixed precision & BF16 mixed precision \\
Trainable parameter precision & FP32 & FP32 & FP32 \\
EMA & None & None& None \\

\midrule
\multicolumn{4}{@{}l}{\textit{Flow matching}} \\
Source / path & Uniform centered sphere / geodesic & Gaussian / linear & Gaussian / linear \\
Prediction / loss & Tangent velocity / Jacobi-weighted MSE & Velocity / MSE & Velocity / MSE \\
Logit-normal $(\mu,\mathrm{std})$ & $(3.8445,1)$ & $(2.5083,1)$ & $(2.5083,1)$ \\
Time postprocessing & None & Percentile stretch, reflection, clamp & Percentile stretch, reflection, clamp \\
Uniform time mixture & None & $10\%$, $\mathcal{U}(0.001,1)$ & $10\%$, $\mathcal{U}(0.001,1)$ \\
\midrule
\multicolumn{4}{@{}l}{\textit{Conditioning}} \\
State conditions & --- & Clean encoded states & Perturbed encoded states \\
Condition-noise strength & --- & $0$ & $\mathcal{U}(0,0.8)$ per video \\
Text / state dropout & $0$ / --- & $0$ / $0$ & $0$ / $0$ \\
\bottomrule
\end{tabularx}
\end{table}

\subsection{Checkpoints and Inference}

Unless stated otherwise, experiments use the $100$k-step state generator and $70$k-step renderer. The full VBench comparison uses stage one continued to $1{,}000$k steps at learning rate $10^{-5}$ and global batch $32$; the renderer remains at $70$k. Table~\ref{tab:sampling_config} summarizes the sampling settings. Stage one uses its shifted grid without terminal stretching; stage two stretches its final nonzero timestep to $0.1$.

\begin{table}[htbp]
\centering
\caption{\textbf{Sampling configuration.} Default inference settings for main experiments.}
\label{tab:sampling_config}
\small
\setlength{\tabcolsep}{4pt}
\renewcommand{\arraystretch}{1.1}
\begin{tabularx}{\textwidth}{@{}>{\raggedright\arraybackslash}p{0.28\textwidth}>{\raggedright\arraybackslash}X>{\raggedright\arraybackslash}X@{}}
\toprule
Configuration & Stage 1 & Stage 2 \\
\midrule
Checkpoint & $100$k steps, $1{,}000$k steps & $70$k steps \\
Solver & Spherical Euler (exponential map) & Euclidean Euler \\
Sampling steps & $30$ & $30$ \\
Schedule shift & $\mu_1\approx3.8445$ & $\mu_2\approx2.5083$ \\
Terminal stretch & None & Last nonzero time set to $0.1$ \\
CFG scale & $3$ & $4$  \\
STG scale / block & $1$ / $28$ & $1$ / $28$ \\
CFG rescale & Disabled & Disabled \\
State in negative-text branch & --- & Same as positive-text branch \\
\bottomrule
\end{tabularx}
\end{table}

Both stages use the negative prompt ``worst quality, inconsistent motion, blurry, jittery, distorted''. Stage two keeps the same state condition in its guidance branches.

\section{Stage-One Sampling and Guidance}
\label{app:sampling}

WorldFlow stage one uses classifier-free guidance (CFG) and spatiotemporal skip guidance
(STG)~\citep{hyung2025stg} simultaneously.
At each solver step, we compute a conditional velocity $v_\theta(\vs_t,t,\vc)$,
a negative-prompt velocity $v_\theta(\vs_t,t,\vc_{\mathrm{neg}})$, and a weakened
velocity $\tilde{v}_\theta(\vs_t,t,\vc)$ obtained by replacing self-attention
mixing in a single mid-network transformer block with a value bypass.
All three branches operate in the shared tangent space at $\vs_t$; we combine
them and then project onto $T_{\vs_t}\mathcal{M}_R$ before taking the
exponential-map step:
\begin{equation}
\begin{aligned}
    \hat{\vv} &= v_{\theta}(\vs_t,t,\vc)
    + (w_{\mathrm{cfg}}\!-\!1)\big(v_{\theta}(\vs_t,t,\vc) - v_{\theta}(\vs_t,t,\vc_{\mathrm{neg}})\big) \\
    &\quad + w_{\mathrm{stg}}\big(v_{\theta}(\vs_t,t,\vc) - \tilde{v}_{\theta}(\vs_t,t,\vc)\big), \\
    \vs_{t+\Delta t} &= \exp_{\vs_t}\!\big(\Delta t\, \Pi_{\vs_t}(\hat{\vv})\big),
    \qquad \Delta t < 0 ,
\end{aligned}
\label{eq:stage1_sampling}
\end{equation}
where $\Pi_{\vs_t}(\vu) = P\vu - \vs_t\langle \vs_t, P\vu\rangle/R^{2}$ is the
tangent projection and $P = I - \tfrac{1}{C}\mathbf{1}\mathbf{1}^{\top}$
removes the channel mean of each token.
Since $\Pi_{\vs_t}$ is linear, combining the branches before projecting is
equivalent to projecting each branch separately and then combining, so the order
does not affect the result.
After each step, the state is re-centered and re-normalized to remain on
$\mathcal{M}_R$ and prevent accumulated drift.

\paragraph{Conversion from endpoint prediction to velocity.}
Stage one is trained by regressing an analytic velocity target, so no conversion
is needed at inference. The $x$-prediction variants used in the geometry ablation
(Sec.~\ref{sec:stage1}) predict the clean endpoint instead, which is converted to
a velocity by
\begin{equation}
\hat{\vv} =
\begin{cases}
(\vx_t - \hat{\vx}_0)/t, & \text{Euclidean geometry},\\[2pt]
-\log_{\vs_t}(\hat{\vs}_0)/t, & \text{hyperspherical geometry},
\end{cases}
\end{equation}
with $t=0$ clean and $t=1$ noise. In the hyperspherical branch the predicted
endpoint is centered and rescaled to radius $R$ before the logarithm, so that
$\hat{\vs}_0$ lies on $\mathcal{M}_R$; the resulting tangent vector is projected
with $\Pi_{\vs_t}$ as in~\eqref{eq:stage1_sampling}, while the Euclidean
branch requires neither step. Because the conversion divides by $t$, the
denominator is floored at $t_\epsilon = 0.05$ to avoid amplification as
$t \to 0$.

\section{Toy Experiment Visualization}
\label{app:toy}

To isolate the effect of flow geometry and prediction parameterization, we
follow~\citet{li2026jit} and construct a synthetic problem where the ground-truth
distribution is known: a two-dimensional distribution embedded onto a centered
hyperspherical shell in $\mathbb{R}^{D}$ of radius $\sqrt{D}$, with $D$
varying from low to high. Specifically, we lay out a spiral in a fixed random
tangent plane of the shell and wrap it onto the shell with the exponential map at
the point of tangency; samples are mapped back with the logarithm map for
visualization.
The intrinsic structure is held fixed while the ambient
dimension grows, so any degradation must be attributed to the modeling choice
rather than data complexity. All four settings use an identical five-layer MLP
with $256$-dimensional hidden units and the same $\vv$-loss; only the geometry
(Euclidean vs.\ hyperspherical) and the prediction parameterization
($\vv$-prediction vs.\ $\vx$-prediction) differ.

\begin{figure}[h]
    \centering
    \includegraphics[width=\textwidth]{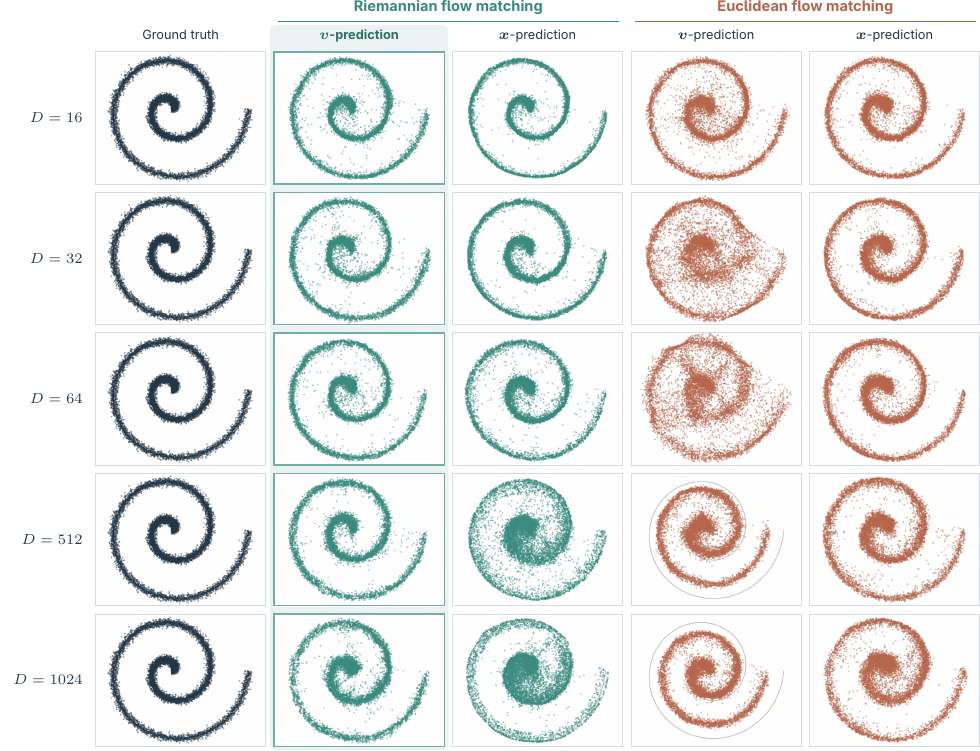}
    \caption{
    \textbf{Toy experiment: flow geometry and prediction parameterization at
    varying ambient dimension.}
    A two-dimensional distribution is embedded onto a centered hyperspherical shell
    in $D$-dimensional space and modeled under four flow matching formulations.
    Samples are projected back to two dimensions for visualization.
    Euclidean flow matching with $\vv$-prediction degrades as $D$ grows and
    fails to recover the distribution at high dimension.
    The remaining three settings remain effective, with Riemannian flow matching
    with $\vv$-prediction being the most consistent across dimensions.
    }
    \label{fig:toy}
\end{figure}

The results confirm the finding of~\citet{li2026jit}: Euclidean $\vv$-prediction
fails at high dimension, while $\vx$-prediction on the same geometry remains
stable.
On the hypersphere the gap between the two prediction spaces disappears, and
$\vv$-prediction is the most consistent of the four.
The key takeaway is not that one prediction space is intrinsically superior, but
that constraining the flow to the representation manifold largely removes
sensitivity to the prediction parameterization.

\section{Sensitivity Analysis of Visual Renderer}
\label{app:sensitivity}

To further evaluate the effectiveness of condition noise augmentation, we degrade the stage-one state continuously and test the robustness of stage-two rendering in Table~\ref{tab:noise_sweep}.
Specifically, encoded states are corrupted as $\tilde{\vs}=\Pi_{\mathcal{M}}(\vs+\sigma\mathbf{k})$ with
$\mathbf{k}$ standard Gaussian and $\Pi_{\mathcal{M}}$ re-centering and
re-normalizing onto $\mathcal{M}_R$, and the result is rendered as usual.

\begin{table}[h]
\centering
\caption{\textbf{Renderer sensitivity to state corruption.} FVD
($\downarrow$) of videos rendered from encoded states perturbed at strength
$\sigma$. The $\sigma=0$ column reproduces the encoded-state column of
Table~\ref{tab:noise_aug}. Without augmentation the renderer breaks down once
$\sigma>0.2$; with augmentation it degrades gracefully up to $\sigma=1.2$.}
\label{tab:noise_sweep}
\footnotesize
\setlength{\tabcolsep}{7pt}
\begin{tabular}{lccccccc}
\toprule
$\sigma$ & 0 & 0.1 & 0.2 & 0.4 & 0.6 & 0.8 & 1.2 \\
\midrule
w/o aug. & \textbf{14.59} & 15.79 & 25.66 & 197.97 & 975.29 & 2189.93 & 4052.22 \\
w/ aug.  & 15.12 & \textbf{15.15} & \textbf{15.45} & \textbf{16.35} & \textbf{17.84} & \textbf{19.90} & \textbf{28.84} \\
\bottomrule
\end{tabular}
\end{table}

At $\sigma=0$ the augmented renderer is marginally worse, $15.12$ against
$14.59$, which reflects the cost of the augmentation. The ordering already
reverses at $\sigma=0.1$, where the two rows read $15.15$ and $15.79$, and the gap
widens from there: without augmentation FVD exceeds $197$ at $\sigma=0.4$ and
grows by more than two orders of magnitude by $\sigma=1.2$, whereas with
augmentation it stays below $30$ throughout. The renderer trained without
augmentation is therefore accurate only for near-encoded states, while the augmented renderer is much more robust under perturbation, preventing error accumulation.

\section{Details of Appearance Editing and Multimodal Rendering}
\label{app:multimodal_edit}

\subsection{Appearance Editing}
\label{app:editing}

Since the state generator and visual renderer take separate prompts at
inference, we denote the state-generation prompt by $\vc_s$ and the rendering
prompt by $\vc_y$:
\begin{equation}
    \vs \sim p_{\theta}(\vs \mid \vc_s), \qquad
    \vy \sim p_{\phi}(\vy \mid \vs, \vc_y).
    \label{eq:editing}
\end{equation}
For standard generation, $\vc_y = \vc_s$. Since the renderer uses text to synthesize details not fully specified by $\vs$, holding the generated state fixed and varying only $\vc_y$ edits the scene's appearance --- color, material, style, lighting --- while retaining its spatiotemporal organization, without additional training (Fig.~\ref{fig:rerender}).

\subsection{Multimodal Rendering}
\label{app:multimodal}

The same generated world states can be rendered into additional visual
modalities through lightweight adaptation:

\begin{equation}
    \vy_m \sim p_{\phi_m}(\vy_m \mid \vs).
    \label{eq:multimodal}
\end{equation}

where $m$ indexes the output modality and $p_{\phi_m}$ the corresponding adapted renderer. We consider depth, segmentation, optical flow, DensePose, and human skeleton. These renderers \emph{use empty prompts}, with $\vs$ providing the only scene-specific condition, so their outputs probe the geometry and dynamics encoded within it. Rather than training a DPT~\citep{ranftl2021dpt} decoder, we reuse the rendering DiT to model uncertainty when rendering temporally dense outputs from sparse states. We find $1$k adaptation iterations at batch size $16$ are sufficient for promising outputs; in practice, we train for $10$k iterations for better results.

As shown in Fig.~\ref{fig:multimodal}, outputs rendered from the same state are spatiotemporally aligned with the RGB video. 

\paragraph{Low-light scenario.}

\begin{figure}[t]
    \centering
    \includegraphics[width=\textwidth]{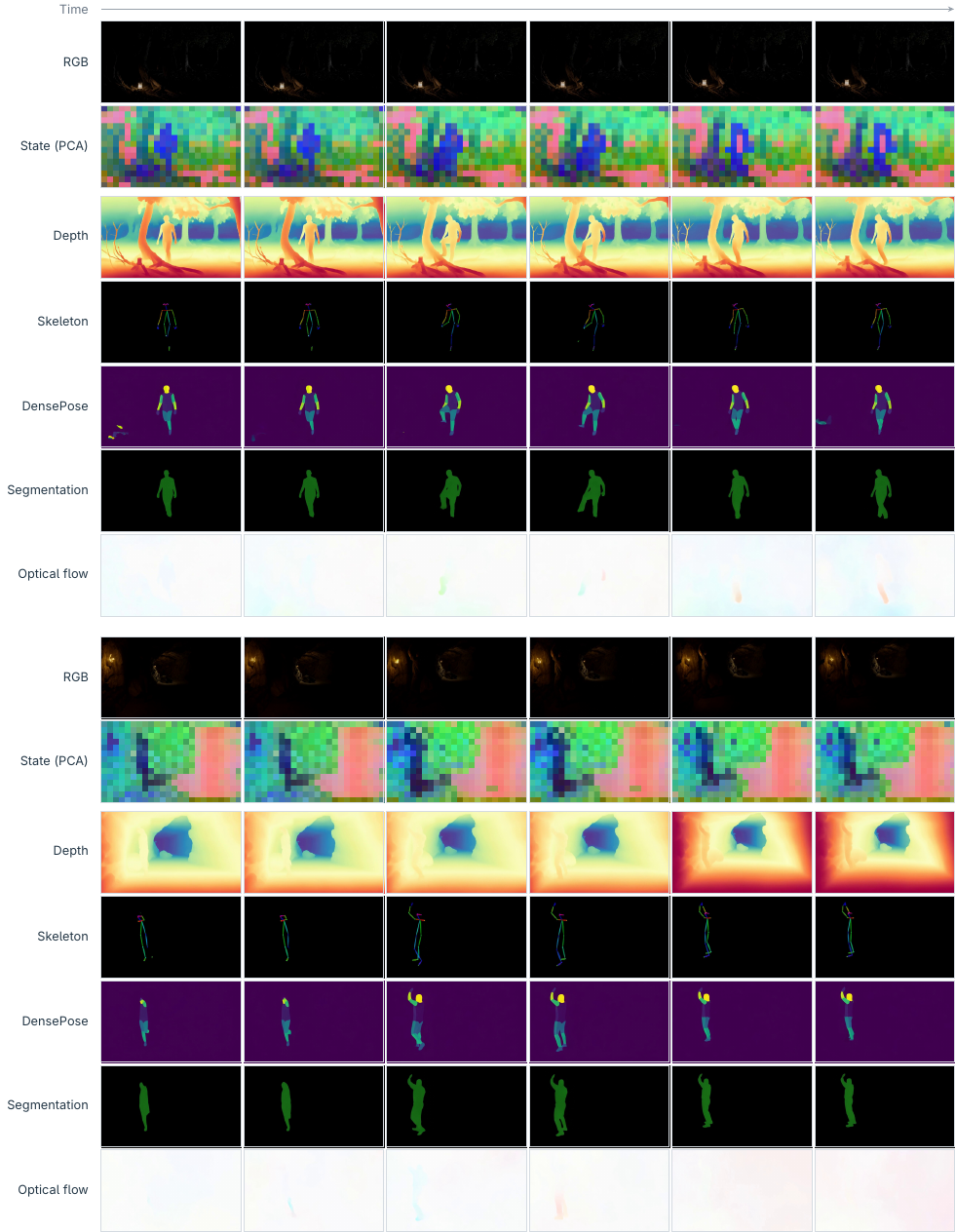}
    \caption{
    \textbf{Low-light multimodal rendering.}
    Top: RGB frames from a low-light prompt, appearing nearly dark, followed by the
    world-state PCA visualization.
    Bottom rows: depth, human skeleton, DensePose, segmentation, and optical flow
    rendered from the same world state with empty text prompts.
    Despite the RGB channel carrying almost no luminance signal, the non-RGB
    outputs remain clearly structured, demonstrating that the world state encodes
    scene geometry and dynamics independently of illumination appearance.
    }
    \label{fig:lowlight}
\end{figure}

We design an extreme scenario to test whether a generated world state does contain structural information without relying on appearance. Specifically, we supply a text prompt describing low-light scenes to both the state generator and the RGB renderer, obtaining an RGB video that is nearly dark; the non-RGB renderers receive only an empty prompt and condition solely on the generated state. Despite the RGB channel carrying almost no luminance signal, depth, optical flow, segmentation, DensePose, and human pose remain clearly structured (Fig.~\ref{fig:lowlight}). Because the state generator operates in representation space rather than pixel space, the semantic and geometric content of a scene is encoded in $\vs$ regardless of how that content manifests visually. Through a different lens, the generated world state reveals scene structure barely visible in RGB.

\begin{figure}[h]
    \centering
    \includegraphics[width=\textwidth]{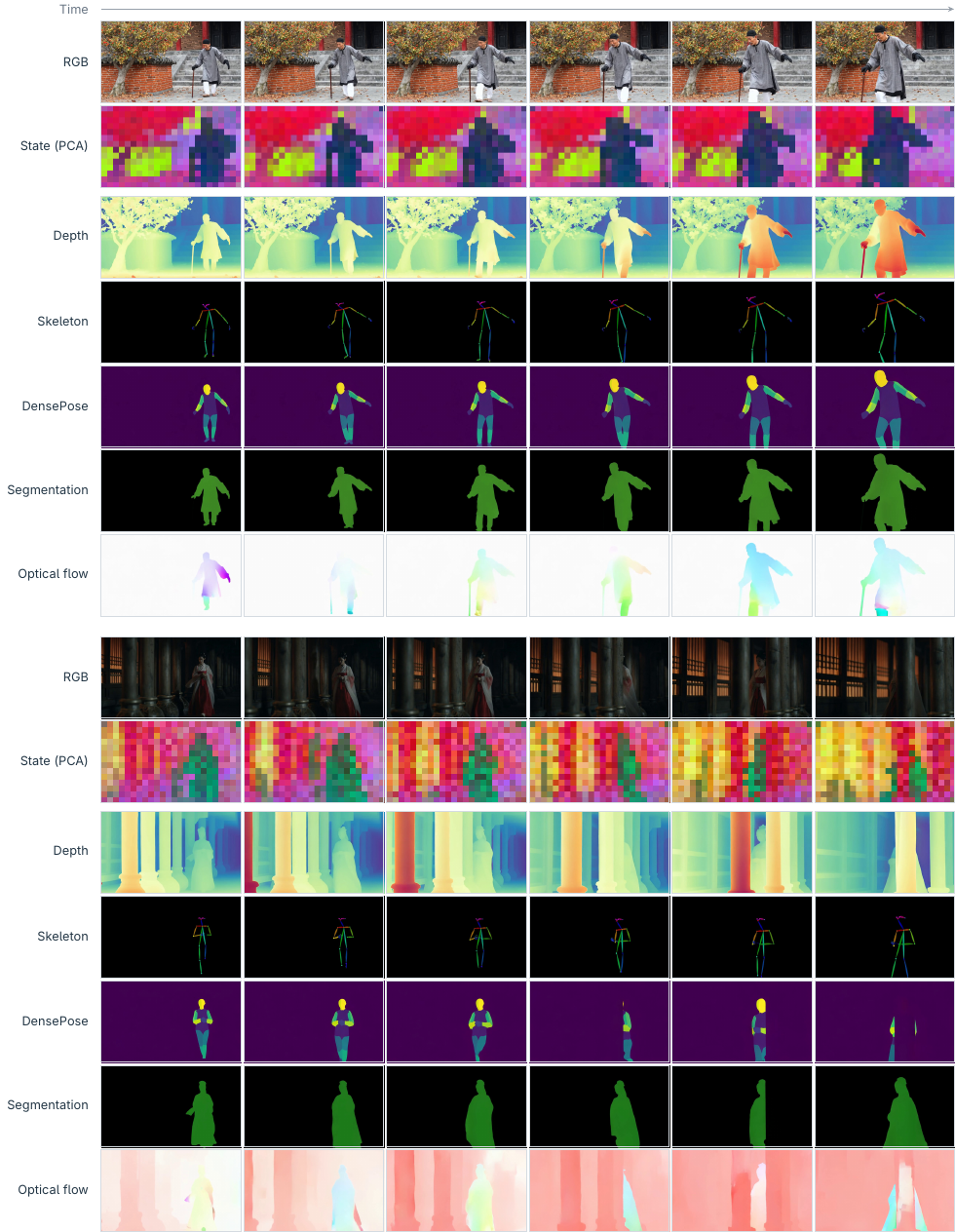}
    \caption{
    \textbf{More multimodal rendering results (1/3).}
    Rows within each example: RGB, world-state visualization, depth, human pose,
    DensePose, object segmentation, and optical flow. Columns show successive
    video frames. All rendered modalities share the same generated world state;
    only the non-RGB renderers use empty text prompts.
    }
    \label{fig:modality0}
\end{figure}

\begin{figure}[h]
    \centering
    \includegraphics[width=\textwidth]{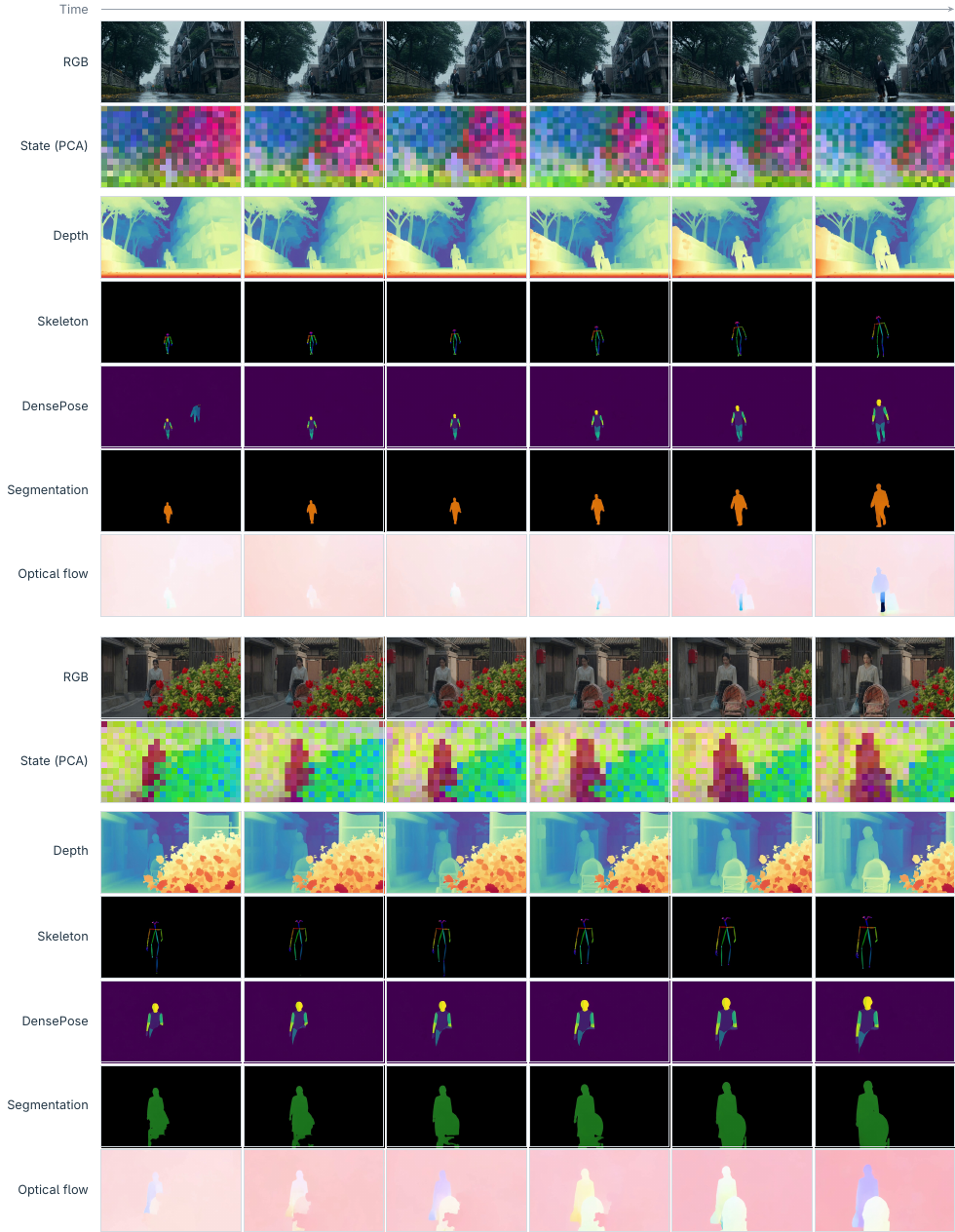}
    \caption{
    \textbf{More multimodal rendering results (2/3).}
    Row order and column meaning are as in Fig.~\ref{fig:modality0}. The shared
    state again drives all six renderings, and the non-RGB branches see no text.
    }
    \label{fig:modality1}
\end{figure}

\begin{figure}[h]
    \centering
    \includegraphics[width=\textwidth]{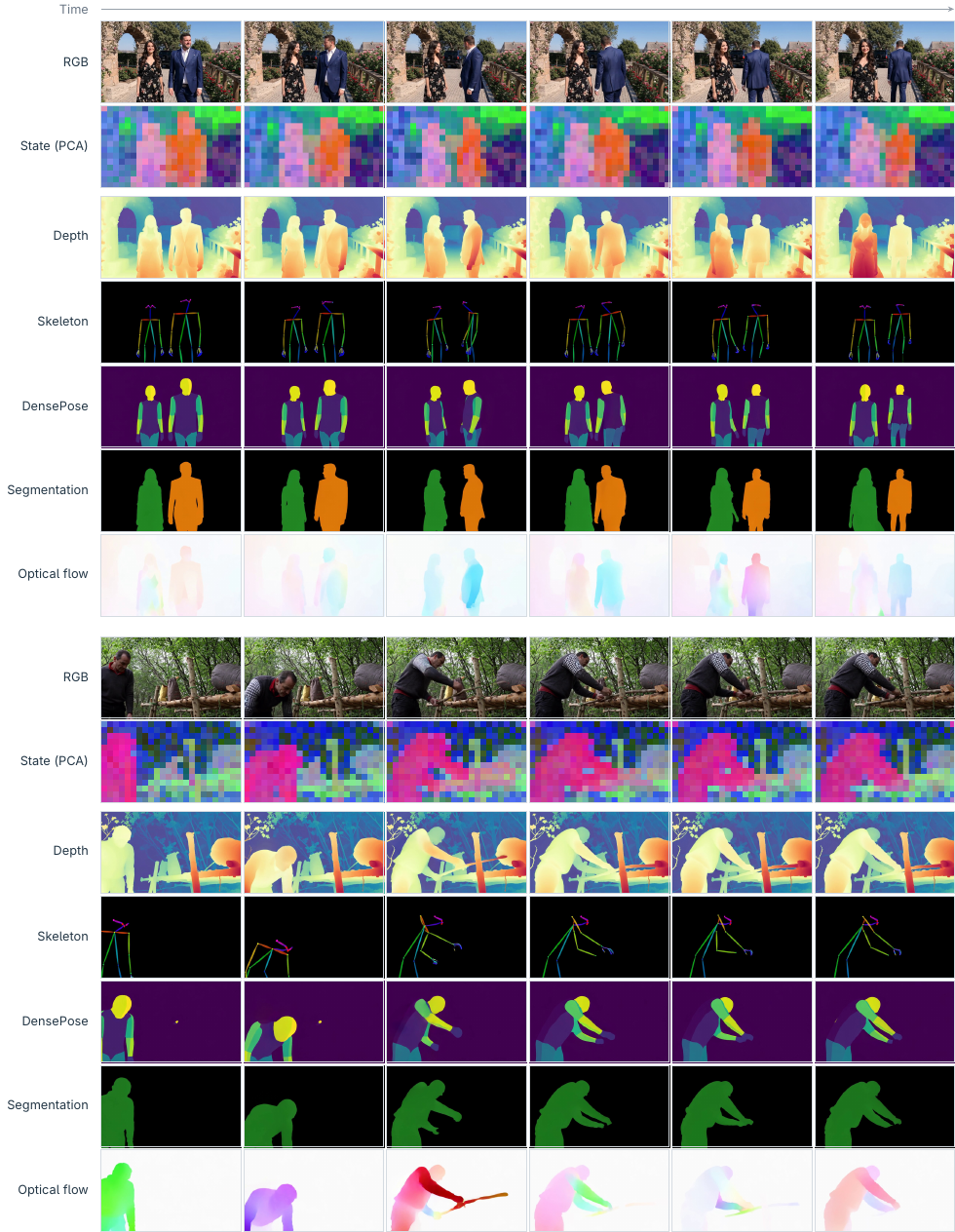}
    \caption{
    \textbf{More multimodal rendering results (3/3).}
    Row order and column meaning are as in Fig.~\ref{fig:modality0}. These clips
    show additional outdoor human-motion scenes.
    }
    \label{fig:modality2}
\end{figure}

\paragraph{Additional multimodal generation visualizations.}
Figures~\ref{fig:modality0}--\ref{fig:modality2} show additional examples
rendered in six modalities from a shared generated world state. The structural alignment across modalities is consistent across prompts involving
human motion and diverse indoor and outdoor scenes.

\end{document}